\documentclass[journal,10pt,twoside]{IEEEtran}

\usepackage[utf8]{inputenc}
\usepackage[T1]{fontenc}

\usepackage{amsmath}
\usepackage{newtxtext,newtxmath}

\usepackage{graphicx}
\usepackage[caption=false,font=footnotesize]{subfig}
\usepackage{booktabs}
\usepackage{multirow}
\usepackage{array}

\usepackage{siunitx}

\usepackage{cite}

\usepackage{url}

\usepackage{microtype}

\usepackage{balance}

\usepackage{fancyhdr}

\usepackage{eso-pic}

\usepackage[
    colorlinks=true,
    linkcolor=black,
    citecolor=black,
    urlcolor=blue
]{hyperref}

\graphicspath{{figures/}}

\fancypagestyle{plain}{%

    \fancyhf{}

    \fancyhead[LO]{%
        \fontsize{8}{9}\selectfont
    }

    \fancyhead[RO]{%
        \fontsize{8}{9}\selectfont
        \thepage%
    }

    \fancyhead[LE]{%
        \fontsize{8}{9}\selectfont
        \thepage%
    }

    \fancyhead[RE]{%
        \fontsize{8}{9}\selectfont
    }

    \fancyfoot{}

}

\begin{document}

%
%
%
%

\AddToShipoutPictureFG*{%
    \AtPageUpperLeft{%
        \put(
            \LenToUnit{0.72in},
            \LenToUnit{-0.43in}
        ){%
            \makebox[0pt][l]{%
                \fontsize{8}{9}\selectfont
            }%
        }%
    }%
}


\title{%
Evaluating Compression Techniques for 3D Gaussian Splatting-based Immersive Scene Streaming over
5G/B5G Networks
}


\author{%
Jhojan Asdrubal Orozco Mompotes,
Andres Felipe Muñoz Prado,
Daniela Andrea Diaz Medina,
and Carlos Hernan Tobar Arteaga%
%
\thanks{%
}%
%
\thanks{%
Jhojan A. Orozco, Andres F. Prado, Daniela A. Diaz, and Carlos H. Tobar are with the Department of Telematics and the Telematics Engineering Group, Faculty of Electronics and Telecommunications Engineering, Universidad del Cauca, Popayán, Colombia
(e-mails: \{jhorozco, amunozprado, danddiaz, carlost\}@unicauca.edu.co).%
}%
%

%
\thanks{%
}%
}

\maketitle

%

\begin{abstract}

Immersive 3D scene streaming over fifth-generation and beyond (5G/B5G) networks is expected to support demanding applications such as extended reality, holographic communication, and interactive volumetric visualization. Gaussian-based scene representations, including 3D Gaussian Splatting (3DGS) and its dynamic extensions, provide high visual quality and real-time rendering capabilities, but their deployment over mobile networks remains constrained by large data volumes, reconstruction complexity, and stringent delivery requirements. In this context, compression is essential not only to reduce storage and transmission overhead, but also to enable scalable immersive content delivery under bandwidth and concurrency constraints. This paper presents an end-to-end evaluation of compression-aware delivery strategies for Gaussian-based immersive scene streaming over a free5GC-based 5G/B5G user-plane platform. The evaluation considers application-layer HTTP delivery through the Data Network--UPF--gNB/RAN--UE path and compares compact model-level delivery with expanded sequence delivery, where dynamic scenes are reconstructed as multiple PLY files before transmission. This setup makes it possible to analyze how compression level, delivery format, user-plane forwarding, GTP tunneling, bandwidth availability, and concurrent access affect streaming performance. The results show that delivery format is a dominant factor in end-to-end behavior: compact model-level representations and compressed scene formats reduce transmission overhead, download time, and playback interruptions, whereas expanded reconstructed sequences remain less scalable even under high-bandwidth conditions. These findings demonstrate that efficient immersive scene streaming over 5G/B5G networks requires compression-aware delivery mechanisms that jointly account for representation size, content organization, and user-plane transmission behavior.

\end{abstract}





\section{Introduction}

\IEEEPARstart{I}{mmersive} 3D scene streaming is expected to become one of the most demanding service categories in fifth-generation and beyond (5G/B5G) networks \cite{Toward6G}. Unlike conventional video delivery, immersive communication services require the transmission of spatially rich and temporally consistent 3D scene representations capable of supporting interactive visualization, free-view navigation, telepresence, remote collaboration, and extended reality (XR) applications \cite{MixedTelepresence}. These services impose stringent requirements on bandwidth, latency, transmission stability, and scalability under concurrent access conditions \cite{petkova2024way}. As a result, efficient immersive scene delivery depends not only on network capacity, but also on the representation, compression, transmission, reconstruction, and rendering mechanisms adopted for 3D content \cite{akyildiz2022holographic}.


In this context, 3D Gaussian Splatting (3DGS) has emerged as an effective representation technique for immersive 3D scenes. By modeling scenes as collections of anisotropic Gaussian primitives with geometric and appearance attributes, 3DGS supports real-time visualization while preserving fine visual details \cite{3DGS}.Building on this static-scene representation, dynamic extensions such as 4D Gaussian Splatting (4DGS) incorporate temporal deformation components that allow time-varying scenes to be represented through a canonical Gaussian model and additional spatiotemporal parameters. This continuity between 3DGS and 4DGS makes Gaussian-based representations particularly attractive for immersive streaming scenarios, where high visual quality, temporal consistency, and interactive rendering are required \cite{4DGS}.

Despite these advantages, deploying Gaussian-based immersive content over 5G/B5G networks remains challenging. High-fidelity 3DGS and 4DGS representations can produce large volumes of geometric, appearance, and temporal data, increasing both storage and transmission requirements. In dynamic scenarios, the delivery format becomes particularly important, since the same scene may be transmitted either as a compact trained representation or as an expanded temporal sequence of reconstructed scene states. These alternatives lead to different trade-offs in transmitted data volume, number of transferred files, client-side reconstruction cost, startup delay, and playback readiness \cite{Toward6G}.

Compression techniques therefore become essential for reducing transmission overhead while preserving reconstruction fidelity and rendering quality \cite{Compression3DGS_survey}. In the context of
Gaussian-based immersive scene streaming, a variety of approaches have been proposed to reduce model complexity and data volume while maintaining efficient rendering and visual consistency during transmission and playback \cite{5_fan2024lightgaussianunbounded3dgaussian,3_Reducing_memory_sh_reduction,1_lee2025optimizedminimal4dgaussian,2_azzarelli2024waveplanescompact_hexplanes,4_huang2025entropygsefficient_entropycoding}. These techniques can be applied individually or in combination to achieve different compression levels, introducing trade-offs between representation size, reconstruction fidelity, rendering performance, and network resource utilization. Understanding these trade-offs is fundamental for designing efficient delivery strategies for immersive scene streaming over 5G/B5G networks.

To address this issue, this paper presents an end-to-end evaluation of compression-aware delivery strategies for Gaussian-based immersive scene streaming over a free5GC-based 5G/B5G user-plane platform \cite{free5gc}. The evaluation focuses on the application-layer delivery of Gaussian-based scene files through the Data Network--UPF--gNB/RAN--UE path. In this setup, immersive content is transmitted as HTTP traffic over the 5G user plane, enabling the analysis of user-plane forwarding, GTP tunneling, protocol processing, bandwidth profiles, and concurrent access conditions.

Unlike approaches that consider compression solely as a storage optimization mechanism, this work examines how both compression and delivery format influence transmission efficiency and streaming scalability. Specifically, the evaluation compares compact model-level delivery, in which native or compressed Gaussian-based representations are transmitted directly, with expanded sequence delivery, in which the dynamic scene is first reconstructed as a sequence of PLY files before transmission. This comparison helps determine whether end-to-end performance is governed only by network capacity or also by the structure, granularity, and organization of the transmitted immersive content.

The results indicate that the delivery strategy plays a critical role in the end-to-end performance of Gaussian-based immersive scene streaming. Compact model-level representations and compressed scene formats substantially reduce transmission overhead and improve scalability under limited bandwidth and concurrent access conditions. Conversely, expanded reconstructed scene sequences generate higher network loads, longer download times, and persistent playback interruptions, even when bandwidth availability is increased. These findings demonstrate that efficient immersive scene delivery depends not only on network capacity, but also on compression-aware mechanisms capable of optimizing data transmission while maintaining reconstruction and rendering performance in 5G/B5G environments.

The main contributions of this paper are summarized as follows:

\begin{itemize}
    \item A comparative analysis of compression techniques for Gaussian-based immersive scene streaming, assessing their impact on reconstruction fidelity, rendering quality, and transmission efficiency.    
    
    \item An end-to-end experimental evaluation of compressed immersive scene streaming over a 5G/B5G platform, examining the effects of compression and delivery strategies on network performance and streaming scalability.
\end{itemize}

The remainder of this paper is organized as follows. Section~II reviews related work. Section~III presents the proposed evaluation framework. Section~IV discusses the experimental results. Finally, Section~V concludes the paper and outlines future research directions.

\section{Related Work}


3DGS has emerged as an efficient representation technique for real-time radiance field rendering \cite{Jiang2024GaussianPortraits}. Unlike implicit neural representations that require computationally expensive volumetric sampling, 3DGS models a scene as a collection of anisotropic Gaussian primitives defined by geometric and appearance attributes, including position, covariance, opacity, and view-dependent color \cite{3DGS}. 
During rendering, these primitives are projected onto the image plane and composited through alpha blending, enabling high-quality novel-view synthesis with efficient rasterization \cite{3DGS}. Due to its explicit and compact representation structure, 3DGS has become an attractive alternative for immersive scene streaming and interactive visualization systems \cite{TowardVRAND3DUser_Avatar2}.

Recent advances in Gaussian-based scene representations have extended these approaches to support temporally evolving immersive environments. Instead of reconstructing fully independent scene models for each time instant, dynamic Gaussian-based techniques incorporate temporal variations directly into the scene representation, improving temporal coherence while reducing reconstruction redundancy \cite{4DGS}. These characteristics make Gaussian-based representations a promising solution for immersive scene streaming, enabling high visual quality and efficient real-time rendering \cite{Toward6G}.

Despite these advantages, the transmission of Gaussian-based immersive scenes introduces important networking and scalability challenges. High-fidelity scene representations can generate substantial geometric and visual data volumes, particularly in dynamic streaming scenarios \cite{TowardFullScene,Avatar10}. Consequently, efficient compression and delivery strategies become essential for reducing transmission overhead while preserving reconstruction fidelity and rendering quality \cite{Compression3DGS_survey}. Different delivery approaches, including compact model-level representations and expanded reconstructed scene sequences, produce distinct trade-offs in terms of transmission efficiency, reconstruction complexity, and network resource consumption \cite{comparative2024}. Therefore, the selection of compression and delivery mechanisms becomes a key factor for scalable immersive scene streaming over 5G/B5G networks.


Regarding 3D scene compression, several studies have investigated strategies to reduce the transmission and storage requirements of immersive content while preserving visual quality and rendering performance. For example, factorized scene representations such as K-Planes have been evaluated against conventional approaches, including Video-based Point Cloud Compression (V-PCC), for volumetric streaming applications \cite{comparative2024}. Other approaches include saliency-guided compression techniques that prioritize perceptually important regions \cite{Saliency-Guided}, layered neural representations designed to reduce transmission overhead \cite{TowardFullScene}, and lightweight reconstruction pipelines that improve the efficiency of real-time rendering systems \cite{realtime2023}. 

In the context of Gaussian-based scene representations, recent works have focused on reducing the memory footprint and transmission requirements of 3DGS models while preserving reconstruction fidelity and rendering quality \cite{bagdasarian20253dgszipsurvey3dgaussian}. Existing approaches include Gaussian pruning \cite{5_fan2024lightgaussianunbounded3dgaussian}, spherical harmonics (SH) reduction \cite{3_Reducing_memory_sh_reduction}, attribute quantization \cite{1_lee2025optimizedminimal4dgaussian}, entropy coding \cite{4_huang2025entropygsefficient_entropycoding}, and structural optimization techniques for reducing spatial redundancy \cite{Compression3DGS_survey}. Dynamic Gaussian-based representations have also incorporated compact spatio-temporal encoding strategies to reduce redundancy and improve transmission efficiency in temporally evolving scenes \cite{4DGS,1_lee2025optimizedminimal4dgaussian}. 

Despite these advances, compression techniques introduce trade-offs that directly affect immersive scene streaming systems \cite{bagdasarian20253dgszipsurvey3dgaussian}. Quantization may reduce attribute precision \cite{1_lee2025optimizedminimal4dgaussian}, pruning can remove relevant geometric or appearance information \cite{5_fan2024lightgaussianunbounded3dgaussian}, and SH reduction may affect view-dependent rendering quality \cite{3_Reducing_memory_sh_reduction}. Furthermore, compression not only modifies the amount of transmitted data, but also impacts reconstruction complexity, rendering performance, and delivery scalability at the receiver side \cite{Compression3DGS_survey}. Consequently, evaluating Gaussian-based immersive scene streaming requires considering the complete delivery pipeline, including compression strategy, delivery format, network transmission behavior, and reconstruction performance under different bandwidth conditions.

\section{Proposed Evaluation Framework}



\subsection{System Architecture}

\begin{figure*}[t]
\centering
\includegraphics[width=7.2in]{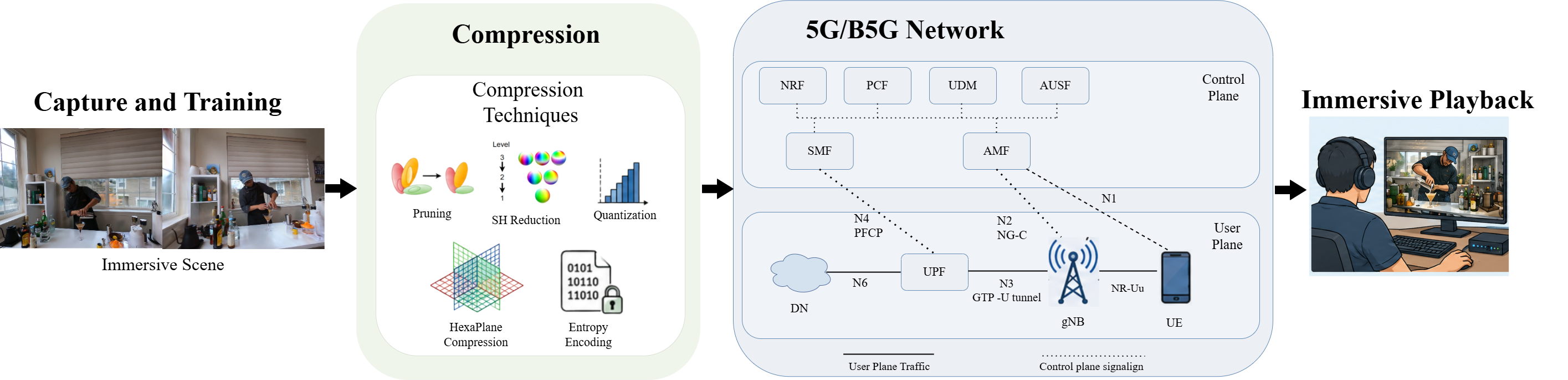}
\caption{Architecture of the proposed Gaussian-based immersive scene streaming framework over 5G/B5G networks. 
}
\label{fig:small_pipeline}
\end{figure*}

Fig.~\ref{fig:small_pipeline} presents the proposed immersive scene streaming system. The architecture is organized as an end-to-end processing chain that connects capture and training, compression, 5G/B5G network, and immersive playback. This organization enables the evaluation of how representation format, compression strategy, and network transmission affect the technical feasibility of immersive scene streaming.

The system starts from an immersive scene captured from multiple viewpoints. The captured data are processed to estimate camera parameters and generate the geometric initialization required for Gaussian-based reconstruction \cite{colmap}. The framework supports both static and temporally evolving scenes by using Gaussian-based representations as the common reconstruction model.

After model generation, the system applies a compression stage before network delivery. This stage reduces the size of the scene representation and produces an encoded version suitable for transmission. The delivery stage then transfers either compact model-level content or an expanded temporal representation through the 5G/B5G network path. At the receiver side, the content is decoded, reconstructed when required, and prepared for immersive playback and metric evaluation.


\subsection{Compression and Delivery Strategies}
\subsubsection{Compression process}

Compression is performed as a post-training process applied to the
Gaussian-based representation generated after scene reconstruction. For
temporally evolving scenes, the trained model is treated as a compact
representation because it encodes the scene through two complementary
components: canonical Gaussian parameters, which describe spatial structure and
appearance, and temporal deformation parameters, which represent scene evolution
over time \cite{4DGS}. Therefore, compression reduces both spatial and temporal components
before network delivery.

Following the Gaussian-based scene representation \cite{3DGS} and dynamic deformation model \cite{4DGS}, let the trained Gaussian-based model be defined as
\begin{equation}
\label{eq:model_compression}
\begin{aligned}
M &= (G,\Theta), \qquad G=\{g_i\}_{i=1}^{N},\\
g_i &= (\mathbf{x}_i,o_i,\mathbf{s}_i,\mathbf{r}_i,
\mathbf{f}^{dc}_i,\mathbf{f}^{rest}_i),\\
\Theta &= (\mathcal{H},\Phi), \qquad
\mathcal{H}=\{P_{xy},P_{xz},P_{yz},P_{xt},P_{yt},P_{zt}\},\\
\mathcal{C}_k &: M \mapsto \widetilde{M}_k,\\
\mathcal{C}_k^{*} &=
\arg\min_{\mathcal{C}_k}
\lambda_s S(\widetilde{M}_k)+
\lambda_t T_{dec}(\widetilde{M}_k)+
\lambda_e E_{rec}(\widetilde{M}_k)\\
&\text{s.t. } Q(\hat{I}_k,I)\geq Q_{\min}.
\end{aligned}
\end{equation}

\noindent where $G$ is the set of Gaussian primitives and $\Theta$ represents
the temporal deformation component. Each primitive $g_i$ contains position
$\mathbf{x}_i$, opacity parameter $o_i$, anisotropic scale $\mathbf{s}_i$,
rotation $\mathbf{r}_i$, direct-current (DC) color coefficients
$\mathbf{f}^{dc}_i$, and higher-order spherical harmonics (SH) coefficients
$\mathbf{f}^{rest}_i$. 

The temporal component $\Theta$ is represented by
HexPlane grids $\mathcal{H}$ and auxiliary deformation parameters $\Phi$. The set
$\mathcal{H}$ contains spatial planes $(P_{xy},P_{xz},P_{yz})$ and
spatiotemporal planes $(P_{xt},P_{yt},P_{zt})$, which encode spatial structure
and temporal variation in the scene. The term $\Phi$ groups the auxiliary
parameters used to transform the canonical Gaussian representation over time,
such as the feature aggregation and deformation prediction parameters.

The operator $\mathcal{C}_k$ denotes the $k$-th compression operation or
configuration applied to the trained model, and $\widetilde{M}_k$ is the
compressed model obtained after applying it. The term $\mathcal{C}_k^{*}$
represents the selected compression configuration that minimizes the weighted
cost function. In this formulation, $S(\widetilde{M}_k)$ is the compressed model
size, $T_{dec}(\widetilde{M}_k)$ is the decoding time, and
$E_{rec}(\widetilde{M}_k)$ is the reconstruction distortion. The function
$Q(\hat{I}_k,I)$ denotes a visual quality metric computed between the
reconstructed image $\hat{I}_k$ and the reference image $I$, while $Q_{\min}$
is the minimum acceptable quality level.


The compression process incorporates Gaussian pruning, spherical harmonics (SH) reduction, and parameter quantization. Gaussian pruning reduces model complexity by removing low-contribution primitives according to their activated opacity $\alpha_i=\sigma(o_i)$ and a predefined threshold $\tau_{\alpha}$, where $\sigma(\cdot)$ is the sigmoid activation function and $\alpha_i$ is the effective opacity of the $i$-th Gaussian \cite{5_fan2024lightgaussianunbounded3dgaussian}. SH reduction decreases the number of view-dependent appearance coefficients associated with each Gaussian; if $L$ is the maximum SH degree, the number of coefficients per color channel grows as $(L+1)^2$ \cite{3_Reducing_memory_sh_reduction}. Parameter quantization lowers the numerical precision of Gaussian attributes, reducing both storage requirements and transmission overhead \cite{1_lee2025optimizedminimal4dgaussian}. The compression pipeline is configurable, allowing these techniques to be applied individually or combined into different compression configurations for evaluation. 



HexPlane compression is applied to the deformation component $\Theta$ by
reducing the complexity of the learned planes in $\mathcal{H}$ through precision
reduction or low-rank approximation. For a learned plane
$P\in\mathbb{R}^{H_P\times W_P}$, the low-rank approximation is expressed as
\begin{equation}
\label{eq:hexplane_svd}
P \approx U_r \Sigma_r V_r^\top, \qquad r \ll \min(H_P,W_P).
\end{equation}
These operations decrease the storage requirements of the deformation
representation while preserving its ability to encode scene variations. Since
the planes in $\mathcal{H}$ encode spatial and spatiotemporal information, their
compression may affect temporal fidelity and motion consistency in addition to
static visual appearance \cite{2_azzarelli2024waveplanescompact_hexplanes}.

After representation-level compression, entropy coding is applied as a final
coding step to exploit statistical redundancy in the serialized compressed
model. Unlike pruning, SH reduction, quantization, or HexPlane compression,
entropy coding does not directly remove scene components; instead, it maps the
serialized representation into a compact bitstream for storage and transmission
\cite{4_huang2025entropygsefficient_entropycoding}. The entropy-coding process
is modeled as
\begin{equation}
\label{eq:entropy_metrics}
\begin{aligned}
y_k &= \operatorname{Ser}(\widetilde{M}_k), \qquad
b_k = \operatorname{Enc}(y_k),
\end{aligned}
\end{equation}
where $y_k$ denotes the serialized compressed model and $b_k$ represents the
resulting encoded bitstream.

In this work, entropy coding is implemented as an exploratory module inspired by the entropy-oriented principles of EntropyGS \cite{4_huang2025entropygsefficient_entropycoding}, rather than as a direct reproduction of the original method. The proposed implementation combines attribute-wise quantization, factorized per-channel coding, and distribution-aware probability modeling. Specifically, histogram-based PMFs are used for geometry and SH-DC attributes, Laplace models are used for higher-order SH coefficients, and Gaussian mixture models are used for rotation, scaling, and opacity parameters. However, unlike EntropyGS, this implementation does not include G-PCC-based coding, post-pruning optimization, or a true arithmetic coder. Instead, quantized symbols are reordered according to their PMF rank and subsequently compressed with a byte-level zstd/zlib backend. Accordingly, this configuration is considered an ablation of entropy-aware statistical coding within the proposed compression pipeline.

To evaluate different compression levels and their associated trade-offs, the techniques described above are combined into the configurations summarized in Table~\ref{tab:compression_configs}. These configurations vary key compression parameters, including the pruning threshold, the maximum number of retained Gaussians, the SH degree, the quantization scheme, the deformation compression method, and the entropy-coding level. 

As shown in Table~\ref{tab:compression_configs}, the original uncompressed representation is retained as a baseline reference throughout the evaluation. Among the compressed configurations, the Balanced and Aggressive settings are selected for the network streaming experiments because they represent two complementary operating points: a moderate compression level that balances size reduction and reconstruction quality, and a highly compressed configuration designed to minimize transmission overhead under constrained network conditions. The EntropyGS-inspired and SH-only configurations are primarily included for compression-oriented comparisons and ablation analysis, allowing the individual effects of different compression mechanisms to be systematically evaluated.

\begin{table*}[!h]
\centering
\caption{Compression configurations evaluated in the experiments.}
\label{tab:compression_configs}
\scriptsize
\setlength{\tabcolsep}{4pt}
\renewcommand{\arraystretch}{1.15}
\begin{tabular}{>{\raggedright\arraybackslash}p{2.0cm} >{\raggedright\arraybackslash}p{2.4cm} c >{\raggedright\arraybackslash}p{1.8cm} >{\raggedright\arraybackslash}p{2.2cm} >{\raggedright\arraybackslash}p{2.0cm} >{\raggedright\arraybackslash}p{3.4cm}}
\hline
\textbf{Configuration} & \textbf{Pruning} & \textbf{SH degree} & \textbf{Quantization} & \textbf{HexPlane} & \textbf{Entropy coding} & \textbf{Purpose} \\
\hline

Balanced & $\tau_{\alpha}=0.005$, max. 150k & 1 & float16 & Quantization-based & zlib level 6 & Intermediate operating point between compression efficiency and reconstruction quality. \\

Aggressive & $\tau_{\alpha}=0.01$, max. 80k & 0 & float16 & SVD, rank 4 & zlib level 9 & Maximum compression setting for network-constrained scenarios. \\

EntropyGS-inspired & $\tau_{\alpha}=0.005$, max. 150k & 2 & Attribute-adaptive & Gaussian attributes only & PMF-rank packing + zstd/zlib & Entropy-aware ablation inspired by EntropyGS; not a direct implementation. \\

SH-only & -- & Reduced only & -- & -- & -- & Ablation setting to isolate the impact of SH reduction. \\

\hline
\end{tabular}
\end{table*}

\subsubsection{Delivery strategies}

The delivery strategy determines the form in which the immersive scene is transmitted across the network. In compact model-level delivery, the scene is conveyed as its native trained or compressed representation, requiring only a small number of files to be transferred. This approach minimizes transmission overhead and storage requirements, although additional decoding and reconstruction processes are required at the receiver before rendering.

In contrast, expanded scene delivery transmits a reconstructed sequence of scene states prepared for direct playback. Each element of the sequence corresponds to a temporal sample of the immersive scene; in the evaluated dataset, a total of 300 samples are generated. By offloading reconstruction from the receiver, this strategy simplifies playback and visualization. However, it substantially increases the amount of transmitted data and the number of file transfers, potentially affecting transmission efficiency and streaming scalability.

Table~\ref{tab:streaming_formats} summarizes the delivery strategies considered in this study.

\begin{table}[!h]
\centering
\caption{Streaming formats evaluated in the experiments.}
\label{tab:streaming_formats}
\setlength{\tabcolsep}{4pt}
\renewcommand{\arraystretch}{1.1}
\begin{tabular*}{\columnwidth}{@{\extracolsep{\fill}}p{0.24\columnwidth}p{0.72\columnwidth}@{}}
\hline
\textbf{Format} & \textbf{Description} \\
\hline

Native 4DGS & Compact representation, including the canonical Gaussian model and temporal deformation parameters. \\

Original PLY sequence & Temporal sequence of 300 \texttt{.ply} files exported from the original 4DGS model. \\

Compressed artifact & Compact encoded 4DGS representation transmitted as \texttt{.4dgs} or chunked \texttt{.4dgsc}. \\

Compressed-derived sequence & Temporal sequence of 300 \texttt{.ply} files reconstructed from the compressed model. \\

\hline
\end{tabular*}
\end{table}

\subsection{5G/B5G Experimental Platform}

The immersive scene streaming system was deployed on a free5GC-based 5G experimental platform \cite{free5gc}. In this work, the term 5G/B5G refers to a standards-compliant mobile-core environment that provides the essential network functions required for end-to-end immersive content delivery. The platform enables the evaluation of Gaussian-based scene streaming under realistic mobile-network conditions, including protocol processing, user-plane forwarding, and bandwidth-constrained transmission. As such, it provides a representative experimental environment for analyzing compression and delivery strategies in immersive communication scenarios targeted for 5G, beyond-5G, and future 6G networks.

\begin{figure}[b]
\centering
\includegraphics[width=0.49\textwidth]{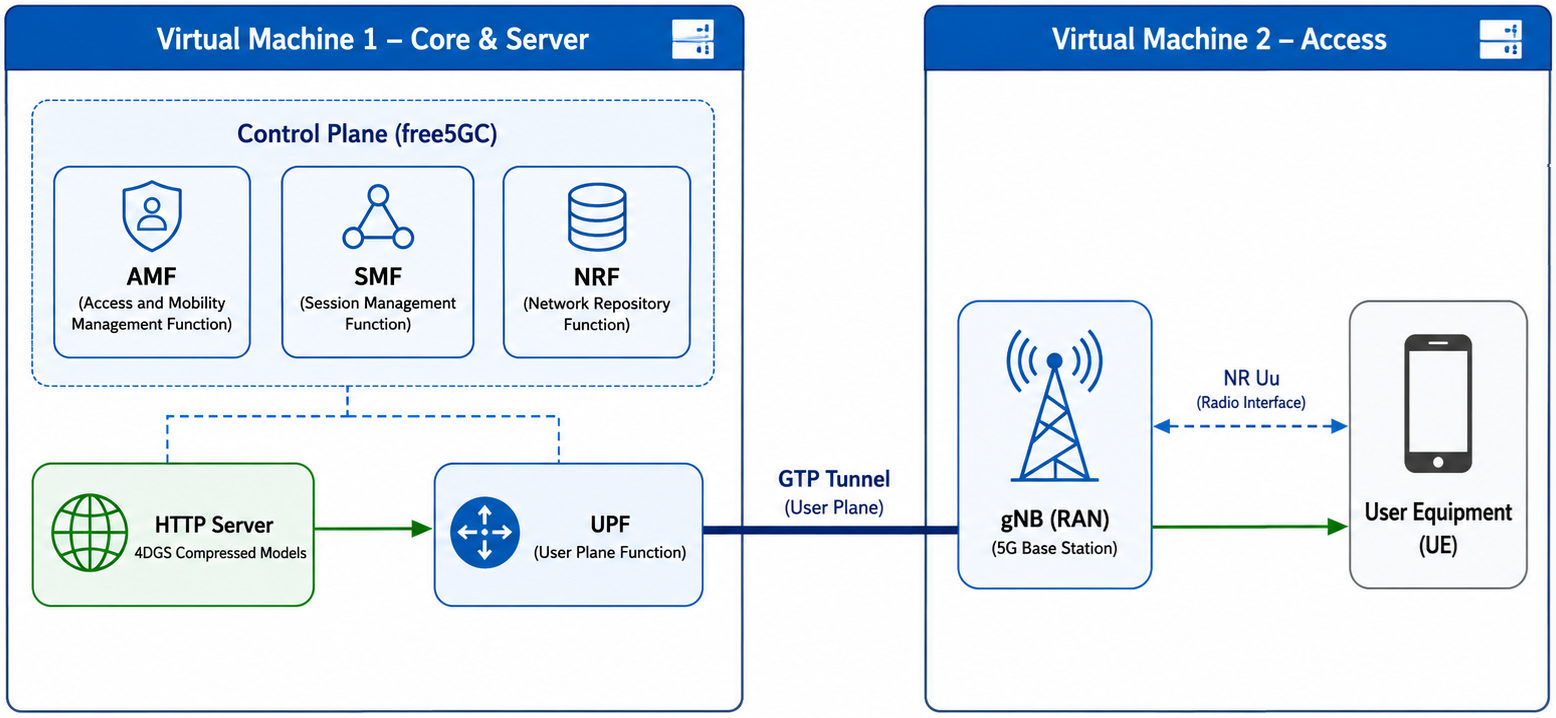}
\caption{free5GC-based 5G/B5G experimental platform for Gaussian-based immersive content delivery.}
\label{fig:free5gc_implementation}
\end{figure}

As shown in Fig.~\ref{fig:free5gc_implementation}, the free5GC-based deployment was organized across two virtual machines (VM). The first VM hosted the 5G core components, including the control-plane functions, the User Plane Function (UPF), and the Data Network where the Gaussian-based content server was deployed. The second VM hosted the UE and RAN/gNB components, providing the client-side access path to the 5G core. Together, both VMs established the end-to-end communication path between the UE/RAN segment and the Data Network segment.

Free5GC provides the control-plane and user-plane functions required to support end-to-end connectivity between the client and the data network. The performance evaluation focuses on the delivery path traversed by the immersive scene content, where Gaussian-based scene representations are transmitted via HTTP from the data network to the client through the UE, gNB/RAN, and UPF components. This deployment enables the analysis of how different delivery strategies interact with mobile-core and user-plane mechanisms, including protocol encapsulation, forwarding operations, and concurrent access conditions, ultimately affecting the transmission efficiency and streaming performance of compact and expanded scene representations.

Application-level immersive content delivery was implemented using HTTP file transfers. In each experiment, the client requested either compact model-level files, including native 4DGS and compressed 4DGS artifacts, or expanded temporal sequences consisting of 300 PLY files. For every transfer, the downloaded data size and total transfer time were recorded, enabling the calculation of download time, startup delay, throughput, and goodput. The Iperf3 tool was used only to characterize the achievable throughput of the user-plane path; it was not used to request or transfer the Gaussian-based immersive scene files.

The scope of this evaluation is intentionally restricted to controlled application-layer immersive content delivery over the 5G user plane. Physical-layer radio impairments, adaptive modulation and coding, HARQ-level retransmissions, carrier aggregation, handover procedures, and user mobility are outside the scope of this work. Therefore, the reported results should be interpreted as application-layer and user-plane delivery performance obtained on a reproducible free5GC-based 5G/B5G platform, rather than as a complete radio-access network performance evaluation.

To assess the impact of network capacity and concurrent access on immersive scene delivery, the evaluation considers three bandwidth profiles: 1~Gbps, 10~Gbps, and 100~Gbps, together with concurrency levels of 1, 3, and 6 simultaneous clients. These configurations support a systematic analysis of how different delivery strategies respond to varying network conditions and user demand levels.

\subsection{Performance Metrics}

As summarized in Table~\ref{tab:metric_groups}, the evaluation metrics are organized according to the main stages of the immersive scene streaming system. Representation and reconstruction metrics characterize the complexity and computational cost of the generated scene models, including compact representation size, exported scene sequence size, number of generated files, preprocessing time, training time, reconstruction time, and export time. These metrics provide insights into the storage requirements and processing overhead associated with scene generation and preparation.

\begin{table}[t]
\centering
\caption{Evaluation metric groups.}
\label{tab:metric_groups}
\setlength{\tabcolsep}{3pt}
\renewcommand{\arraystretch}{1.08}
\begin{tabular}{p{3.0cm} p{5.0cm}}
\hline
\textbf{Metric group} & \textbf{Metrics} \\
\hline

Representation and reconstruction & Model size, PLY sequence size, number of files, preprocessing time, training time, reconstruction time, export time. \\

Compression & Compressed artifact size, compression ratio, storage savings, compression time, decompression time, number of chunks. \\

Objective quality & PSNR, SSIM, LPIPS, VMAF. \\

Network and scalability performance & Download time, startup delay,throughput, and goodput. \\

Subjective QoE & MOS-like perceptual ratings, visual quality, level of detail, visual stability, overall satisfaction, and pairwise preference comparisons. \\

\hline
\end{tabular}
\end{table}

Compression metrics quantify the effectiveness and cost of the post-training compression process. The evaluation considers compressed representation size, compression ratio, storage savings, compression time, decompression time, and the number of generated chunks. Together, these metrics assess the ability of each compression configuration to reduce data volume while accounting for the additional processing overhead introduced by compression and reconstruction operations.

Visual quality metrics are used to quantify the impact of compression on reconstruction fidelity and rendering quality. The evaluation includes PSNR, SSIM, LPIPS, and VMAF, providing complementary objective measures of pixel accuracy, structural consistency, perceptual similarity, and overall visual quality.


Streaming and network performance metrics are used to characterize the behavior of the evaluated delivery strategies over the free5GC-based 5G/B5G experimental platform. Download time quantifies the total duration required to transfer each Gaussian-based representation, while startup delay captures the time elapsed before the content becomes available for playback or initial processing. Goodput measures the effective application-level rate of useful received data, whereas throughput captures the overall transfer rate observed along the user-plane path. Together, these metrics support the analysis of transmission efficiency, playback readiness, network stability, and scalability under different bandwidth and concurrent-access conditions.

In addition, MOS-like perceptual ratings were used to evaluate subjective Quality of Experience (QoE), considering visual quality, level of detail, visual stability, and overall satisfaction. Pairwise preference comparisons were also conducted to identify the delivery configurations perceived as most favorable by the participants.

\subsection{Subjective QoE Evaluation Protocol}
\label{subsec:subjective_qoe_protocol}

In addition to objective reconstruction and perceptual metrics, a subjective QoE evaluation was included to assess how compression influences the perceived quality of the immersive scene. This evaluation is motivated by the perceptual nature of XR and immersive visualization, where visual quality, detail preservation, temporal stability, and user satisfaction may not be fully captured by objective metrics alone. Accordingly, the subjective visual assessment followed the general principles for multimedia and visual quality evaluation described in ITU-T P.910~\cite{itu_p910} and ITU-R BT.500~\cite{itu_bt500}.

The subjective evaluation involved 15 participants with diverse levels of prior experience in 3D environments, interactive visualization, video games, VR, and 3D reconstruction. Each participant assessed four Gaussian-based scene representations: the original 4DGS model, the Aggressive compressed model, the Balanced compressed model, and the SH-only compressed model. The protocol combined two complementary procedures: individual rating assessment and pairwise preference comparison.

In the individual assessment, participants rated each model on a 1--5 scale using four perceptual criteria: visual quality, level of detail, visual stability, and overall satisfaction. These scores were treated as MOS-like subjective QoE indicators, following rating-based quality assessment practices commonly used in multimedia and immersive visual-content evaluation~\cite{itu_p910,itu_bt500,subramanyam2020digitalhumans}. In the pairwise assessment, participants compared all model pairs and selected the preferred representation based on visual detail, overall visual quality, visual stability, and suitability for streaming applications. This protocol complements objective metrics such as PSNR, SSIM, LPIPS, and VMAF with user-perceived quality indicators.

\subsection{Experimental Configuration}

The experimental evaluation uses the \textit{coffee\_martini} scene from the DyNeRF benchmark \cite{dynerf_dataset}. The main dataset characteristics and reconstruction parameters are summarized in Table~\ref{tab:dataset_training}.
\begin{table}[b]
\centering
\caption{Dataset and training configuration.}
\label{tab:dataset_training}
\setlength{\tabcolsep}{3pt}
\renewcommand{\arraystretch}{1.05}
\begin{tabular}{p{2.5cm} p{4.5cm}}
\hline
\textbf{Parameter} & \textbf{Value} \\
\hline

Dataset & \textit{coffee\_martini} \\

Resolution & 1352 $\times$ 1014 pixels \\

Cameras & 18 \\

Frames per camera & 300 \\

Training views & 17 cameras \\

Evaluation view & 1 held-out camera \\

Static model & 3DGS, 10{,}000 iterations \\

Dynamic model & 4DGS, 14{,}000 iterations \\

Initialization & COLMAP point cloud \\

\hline
\end{tabular}
\end{table}

The experimental environment was kept fixed across all tests to ensure reproducibility and fair comparison among delivery strategies. The experiments were conducted on a workstation equipped with an Intel Core i9-14900 processor, an NVIDIA RTX 2000 Ada Generation GPU with 16 GB of dedicated memory, and 32 GB of RAM operating at 4400 MT/s. The host system ran Windows 11, while preprocessing and 3DGS/4DGS training were performed through WSL2 with Ubuntu 24.04.1 LTS. The reconstruction and training pipeline used Python 3.10.18, CUDA 11.8, PyTorch 2.7.0+cu118, and COLMAP 3.13.0. Network transmission experiments were executed in virtual machines running Ubuntu Server with Linux kernel 5.15.0-171-generic.

To facilitate reproducibility and technology transfer, the main implementation and experimental scripts developed for this work have been made publicly available through a GitHub repository [\href{https://github.com/andresmunozp/Evaluating-Compression-Techniques-for-3DGS-Based-Immersive-Scene-Streaming-over-5G-B5G-Networks.git}{GitHub}]. The repository includes the source code for the proposed post-training compression framework, the configuration files for the evaluated compression strategies, benchmarking utilities, and the orchestration, content-delivery, monitoring, and measurement scripts used to conduct the free5GC-based network evaluation. 

\section{Results and Discussion}

\subsection{3DGS Representation and Reconstruction Performance}

Table~\ref{tab:model_generation_summary} summarizes the computational cost, storage requirements, and reconstruction-quality results obtained during scene preparation and Gaussian-based reconstruction. The comparison considers the static 3DGS baseline and the dynamic 4DGS representation in terms of preprocessing and training times, compact representation size, exported PLY size, and objective reconstruction quality metrics.

The evaluation includes PSNR, SSIM, and LPIPS to assess reconstruction fidelity. As shown in Table~\ref{tab:model_generation_summary}, the dynamic 4DGS representation consistently outperforms the static 3DGS baseline. PSNR increases from 20.80~dB to 27.62~dB, while SSIM improves from 0.666 to 0.898, indicating a more accurate reconstruction of scene appearance and structure. Similarly, LPIPS decreases from 0.292 to 0.179, demonstrating a closer perceptual similarity to the reference views. These results confirm the effectiveness of Gaussian-based dynamic reconstruction for representing immersive scenes with higher visual fidelity.

The quality improvement is accompanied by a substantial increase in computational cost. Preprocessing time grows from 5~min to 19.5~min due to the additional reconstruction stages required by the 4DGS pipeline, while training time increases from 1,693~s to 24,492~s, approximately 14.5 times higher than the static baseline. This behavior reflects the additional complexity required to model scene variations while maintaining high reconstruction quality.

The storage analysis reveals an important distinction between the compact scene representation and the reconstructed scene data used for playback. The trained 4DGS representation occupies only 41.64~MB and constitutes the input to the compression stage. In contrast, the exported 300-PLY sequence reaches 9,060~MB because the scene is expanded into individual reconstructed files. Consequently, these representations serve different purposes within the streaming pipeline: the compact model is suitable for compression and model-level delivery, whereas the exported PLY sequence provides a playback-ready representation for evaluating expanded scene delivery strategies.

\begin{table}[t]
\centering
\caption{Model generation cost, representation size, and reconstruction quality.}
\label{tab:model_generation_summary}
\setlength{\tabcolsep}{3pt}
\renewcommand{\arraystretch}{1.05}
\begin{tabular}{lcc}
\hline
\textbf{Metric} & \textbf{3DGS} & \textbf{4DGS} \\
\hline
Scene & track1 & coffee\_martini \\
Preprocessing strategy & Sparse SfM & Sparse SfM + dense MVS \\
Preprocessing time & 5 min & 19.5 min \\
Training iterations & 10,000 & 14,000 \\
Training time & 1,693 s & 24,492 s \\
Compact trained representation & -- & 41.64 MB \\
Exported PLY representation & 1,861.60 MB & 9,060 MB \\
PSNR & 20.80 dB & 27.62 dB \\
SSIM & 0.666 & 0.898 \\
LPIPS & 0.292 & 0.179 \\
\hline
\end{tabular}
\end{table}

\subsection{Compression Performance Analysis}

\begin{figure*}[t]
    \centering
    \includegraphics[width=1.0\textwidth]{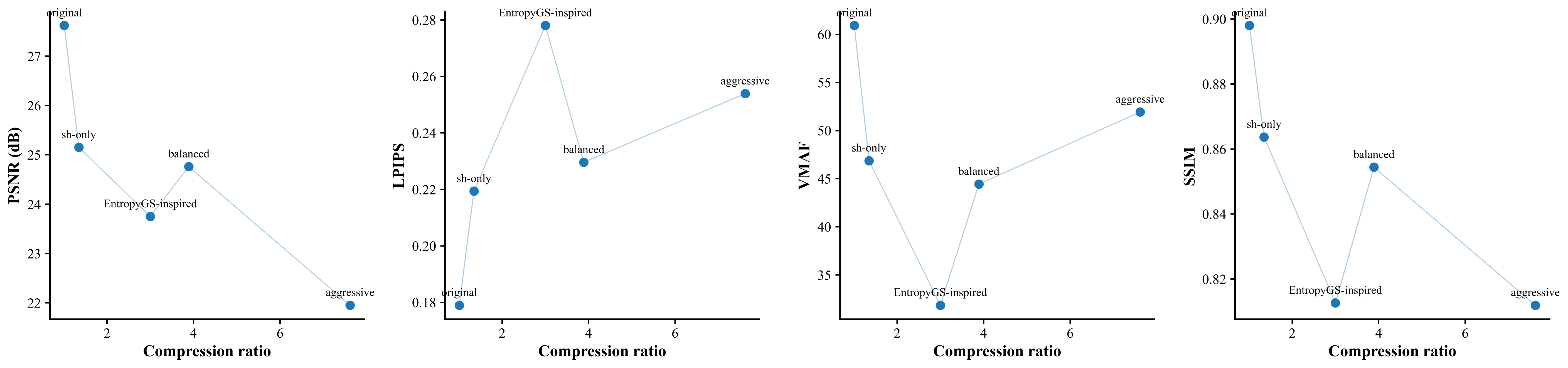}
    \caption{Compression--quality trade-off for the evaluated compression configurations.}
    \label{fig:compression_quality_tradeoff}
\end{figure*}

Table~\ref{tab:compression_quality_summary} summarizes the compression results obtained for the compact Gaussian-based scene representation, while Fig.~\ref{fig:compression_quality_tradeoff} illustrates the relationship between compression ratio and objective visual quality. The evaluation includes encoded size, compression ratio, storage savings, PSNR, SSIM, LPIPS, VMAF, and PLY export time. Compression ratio and storage savings are calculated relative to the original compact representation of 41.64~MB, which serves as the input to the compression stage. Higher values are better for PSNR, SSIM, VMAF, and compression ratio, whereas lower values are better for LPIPS. EntropyGS-inspired denotes an exploratory approximation inspired by entropy-oriented coding, not a direct implementation of EntropyGS.

As shown in Fig.~\ref{fig:compression_quality_tradeoff} and Table~\ref{tab:compression_quality_summary}, the evaluated configurations exhibit different trade-offs between compactness and reconstruction quality. The SH-only configuration preserves the highest visual quality among the compressed alternatives, with PSNR and SSIM values close to the original representation. However, its compression ratio is limited, which reduces its practical relevance for network-constrained streaming scenarios.

The Aggressive configuration achieves the highest compression ratio, reducing the encoded representation to 5.47~MB and providing 86.90\% storage savings. It also yields the shortest PLY export time, decreasing the reconstruction process from 292~s to 48.97~s. However, this gain is obtained at the cost of a noticeable quality reduction, with PSNR decreasing from 27.62~dB to 21.95~dB and SSIM decreasing from 0.8980 to 0.8119, while LPIPS increases from 0.1790 to 0.2539. Therefore, this configuration is mainly suitable for scenarios where transmission efficiency is prioritized over visual fidelity.

The Balanced configuration provides a more favorable operating point for the evaluated streaming pipeline. It achieves 74.30\% storage savings and reduces the encoded representation to 10.70~MB, while maintaining higher PSNR and SSIM values than the Aggressive configuration. 


Overall, these results show that the compression configuration should not be selected only according to the highest compression ratio. Instead, the selected operating point must consider the relationship between size reduction, reconstruction quality, export time, and the target network scenario. For this reason, Balanced and Aggressive were retained as representative compression levels for the network streaming experiments, whereas SH-only and EntropyGS-inspired were used mainly for compression-oriented comparison and ablation analysis.

\begin{table}[t]
\centering
\caption{Summary of compression, objective visual quality, and temporal sequence export results.}
\label{tab:compression_quality_summary}
\scriptsize
\setlength{\tabcolsep}{2pt}
\renewcommand{\arraystretch}{1.18}
\begin{tabular*}{\columnwidth}{@{\extracolsep{\fill}}p{1.0cm}cccccccc@{}}
\hline
\textbf{Config.} & 
\begin{tabular}[c]{@{}c@{}}\textbf{Size}\\\textbf{(MB)}\end{tabular} & 
\begin{tabular}[c]{@{}c@{}}\textbf{Rat.}\end{tabular} & 
\begin{tabular}[c]{@{}c@{}}\textbf{Sav.}\\\textbf{(\%)}\end{tabular} & 
\begin{tabular}[c]{@{}c@{}}\textbf{PSNR}\\\textbf{(dB)}\end{tabular} & 
\textbf{SSIM} & 
\textbf{LPIPS} & 
\textbf{VMAF} & 
\begin{tabular}[c]{@{}c@{}}\textbf{Exp.}\\\textbf{(s)}\end{tabular} \\
\hline
\begin{tabular}[c]{@{}l@{}}Original\\compact\\4DGS\end{tabular} & 41.64 & 1.00 & -- & 27.62 & 0.8980 & 0.1790 & 60.9150 & 292.00 \\
Balanced & 10.70 & 3.89 & 74.30 & 24.76 & 0.8544 & 0.2296 & 44.4373 & 86.22 \\
Aggressive & 5.47 & 7.62 & 86.90 & 21.95 & 0.8119 & 0.2539 & 51.9347 & 48.97 \\
EntropyGS-inspired & 13.88 & 3.00 & 66.70 & 23.75 & 0.8126 & 0.2780 & 31.8471 & 141.77 \\
SH-only & 30.93 & 1.35 & 25.31 & 25.15 & 0.8637 & 0.2194 & 46.8700 & 137.40 \\
\hline
\end{tabular*}
\end{table}

\subsection{Subjective QoE and Perceptual Quality Analysis}
\label{subsec:subjective_qoe_results}

\begin{figure}[b]
    \centering
    \subfloat[Mean subjective ratings.\label{fig:subjective_ratings}]{%
        \includegraphics[width=0.63\linewidth]{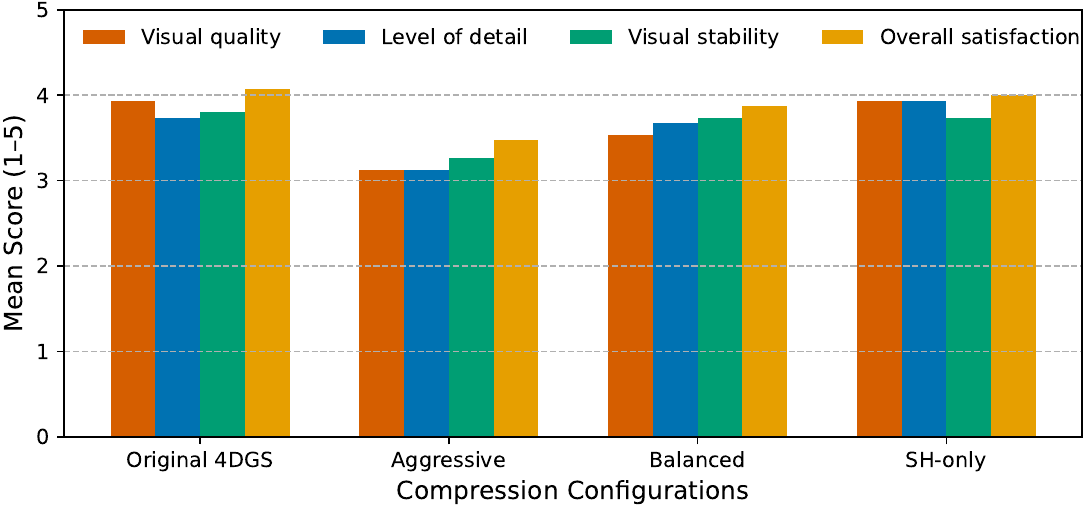}%
    }\hfill
    \subfloat[Preferred configuration.\label{fig:preferred_model}]{%
        \includegraphics[width=0.35\linewidth]{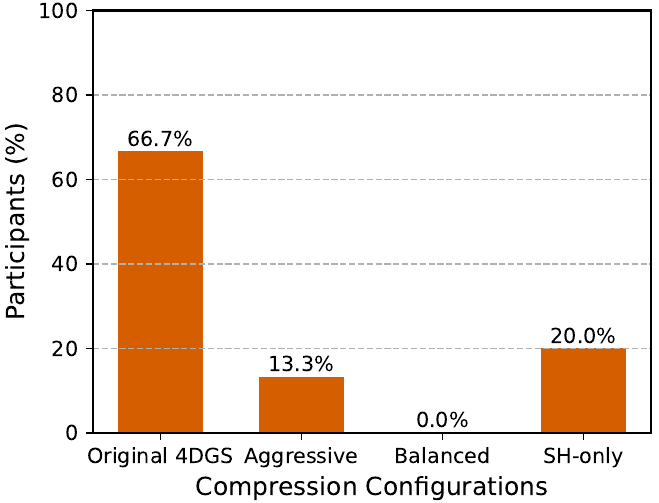}%
    }
    \caption{Subjective QoE evaluation results.}
    \label{fig:subjective_qoe}
\end{figure}

Table~\ref{tab:subjective_qoe} summarizes the mean subjective scores obtained for each evaluated configuration, whereas Fig.~\ref{fig:subjective_qoe} shows the corresponding perceptual ratings and overall preference distribution. The SH-only configuration obtained the highest global mean score, followed closely by the original 4DGS representation. This result suggests that reducing only the spherical harmonic components can preserve a high level of perceived quality, particularly when the compression process does not substantially affect geometry or temporal stability.

\begin{table}[t]
\centering
\caption{Mean subjective QoE ratings for each evaluated configuration on a 1--5 scale.}
\label{tab:subjective_qoe}
\scriptsize
\setlength{\tabcolsep}{3pt}
\renewcommand{\arraystretch}{1.10}
\begin{tabular*}{\columnwidth}{@{\extracolsep{\fill}}lccccc@{}}
\hline
\textbf{Configuration} & \textbf{VQ} & \textbf{Detail} & \textbf{Stability} & \textbf{Sat.} & \textbf{Mean} \\
\hline
Original 4DGS & 3.93 & 3.73 & 3.80 & 4.07 & 3.88 \\
Aggressive & 3.13 & 3.13 & 3.27 & 3.47 & 3.25 \\
Balanced & 3.53 & 3.67 & 3.73 & 3.87 & 3.70 \\
SH-only & 3.93 & 3.93 & 3.73 & 4.00 & 3.90 \\
\hline
\end{tabular*}
\end{table}

The Balanced configuration showed an intermediate perceptual performance. Although it did not achieve the same subjective quality as the original 4DGS and SH-only models, it maintained acceptable ratings in visual quality, level of detail, visual stability, and overall satisfaction. This behavior is particularly relevant because the Balanced configuration also provides substantial storage reduction and improved transmission efficiency. Therefore, it represents a practical operating point when both network performance and perceived quality must be jointly considered.

In contrast, the Aggressive configuration received the lowest subjective ratings. This result indicates that stronger compression, while effective in reducing representation size and transmission overhead, can introduce perceptible degradation in visual detail and overall satisfaction. Accordingly, the subjective evaluation is consistent with the objective quality analysis, in which the Aggressive configuration also exhibited lower PSNR and SSIM values and higher LPIPS scores than the other compressed alternatives.

The preference analysis further indicates that most participants selected the original 4DGS representation as the best option in terms of overall visual quality, followed by SH-only compression. Although the Balanced model was not chosen as the preferred alternative in the global visual-quality vote, its MOS-like scores remained close to those of the higher-quality configurations while providing considerably greater compression efficiency than SH-only. These results suggest that the most suitable compression strategy depends on the target deployment scenario: SH-only is preferable when perceived visual fidelity is the main priority, Aggressive is more appropriate for highly constrained transmission conditions, and Balanced offers a practical compromise between compression efficiency, network performance, and acceptable subjective QoE.

\subsection{Delivery Strategy Evaluation and Network Transmission Performance}

After analyzing reconstruction quality and compression efficiency, this subsection evaluates how different delivery strategies affect immersive scene streaming performance over the 5G/B5G experimental platform. The evaluation compares compact model-level delivery, including native 4DGS and compressed scene representations, with expanded scene delivery, in which the reconstructed scene is transmitted as a sequence of 300 PLY files. The analysis considers download time, startup delay, throughput, and goodput under different bandwidth profiles and concurrent-user conditions.

\begin{figure}[t]
    \centering
    \subfloat[Download time.\label{fig:free5gc_download_vs_band}]{%
        \includegraphics[width=\linewidth]{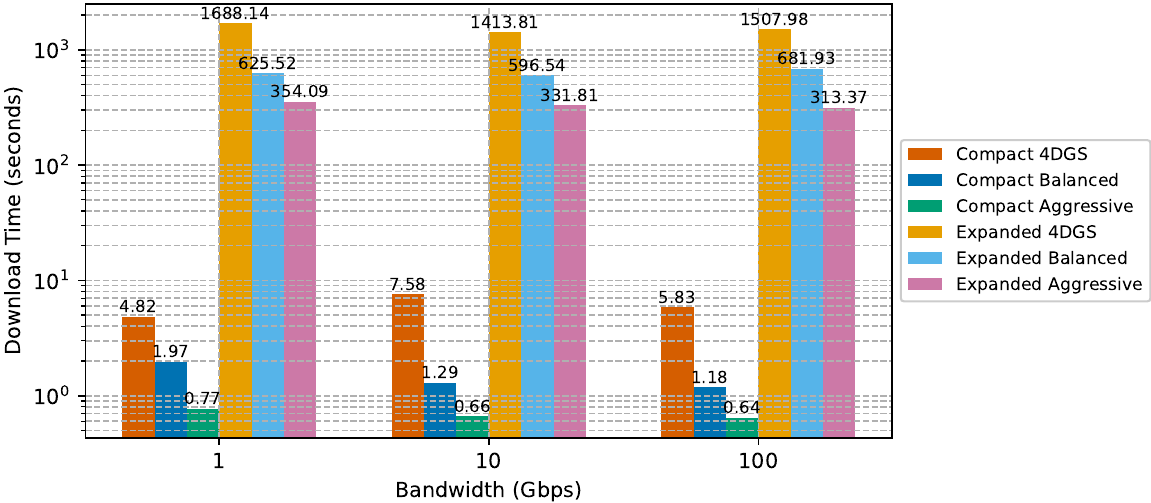}%
    }\par\vspace{0.5em}
    \subfloat[Startup delay.\label{fig:free5gc_startup_vs_band}]{%
        \includegraphics[width=\linewidth]{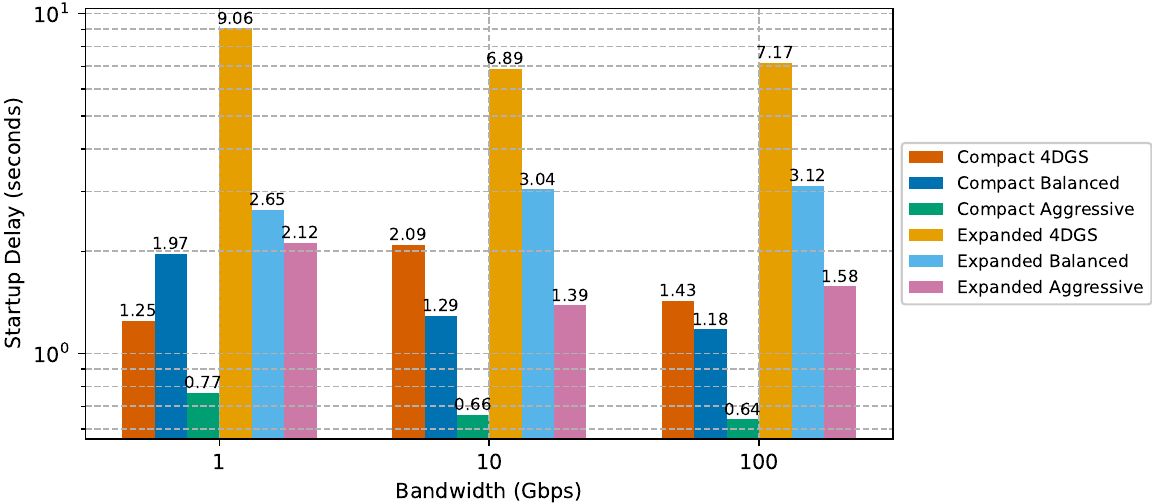}%
    }
    \caption{Network delay metrics as a function of the available bandwidth.}
    \label{fig:free5gc_bandwidth_delay_results}
\end{figure}

Fig.~\ref{fig:free5gc_bandwidth_delay_results} presents the download time and startup delay obtained for the evaluated delivery strategies under different bandwidth profiles with a single client. The results reveal a clear separation between compact model-level delivery and expanded scene delivery. The native 4DGS model and the compressed representations achieve the lowest download times across all bandwidth configurations because only compact scene representations are transferred through the network. Among the compressed alternatives, the \textit{Aggressive} model achieves the shortest download time due to its smaller encoded size, followed by the \textit{Balanced} model. In contrast, the expanded formats require substantially longer transfers, with the expanded 4DGS sequence consistently exhibiting the highest download time.

The effect of bandwidth on both download time and startup delay is limited compared with the influence of the delivery strategy. Increasing the available bandwidth from 1~Gbps to 100~Gbps produces only minor variations for most formats, particularly for expanded representations. This behavior indicates that transmission performance is influenced not only by link capacity, but also by file organization, transfer management, initialization overhead, and processing costs associated with delivering large reconstructed scene sequences. Consequently, compact model-level delivery provides greater benefits than simply increasing network bandwidth, since it reduces the amount of data that must be received and processed before playback can begin.

\begin{figure}[t]
    \centering
    \subfloat[Throughput.\label{fig:free5gc_throughput_vs_band}]{%
        \includegraphics[width=\linewidth]{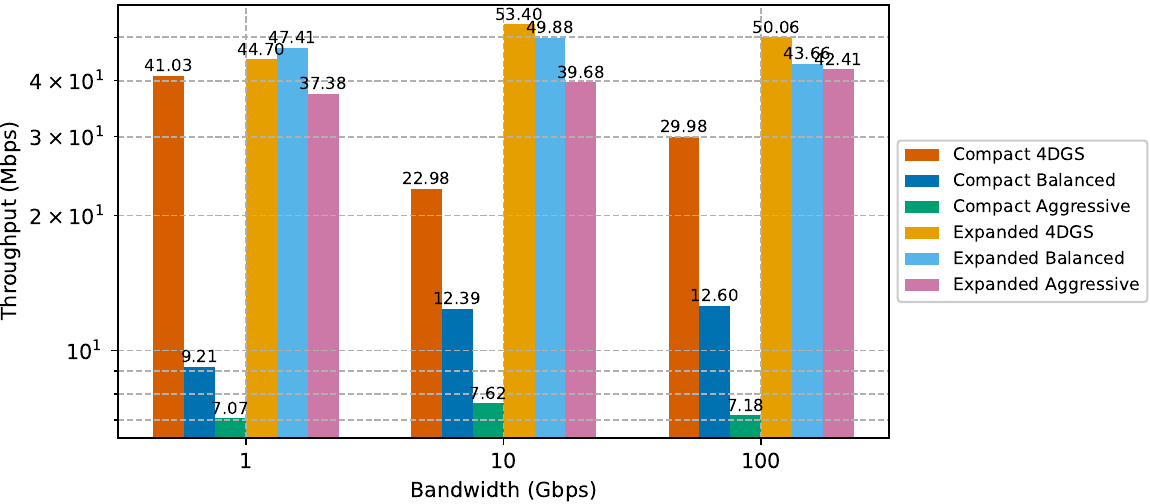}%
    }\par\vspace{0.5em}
    \subfloat[Goodput.\label{fig:free5gc_goodput_vs_band}]{%
        \includegraphics[width=\linewidth]{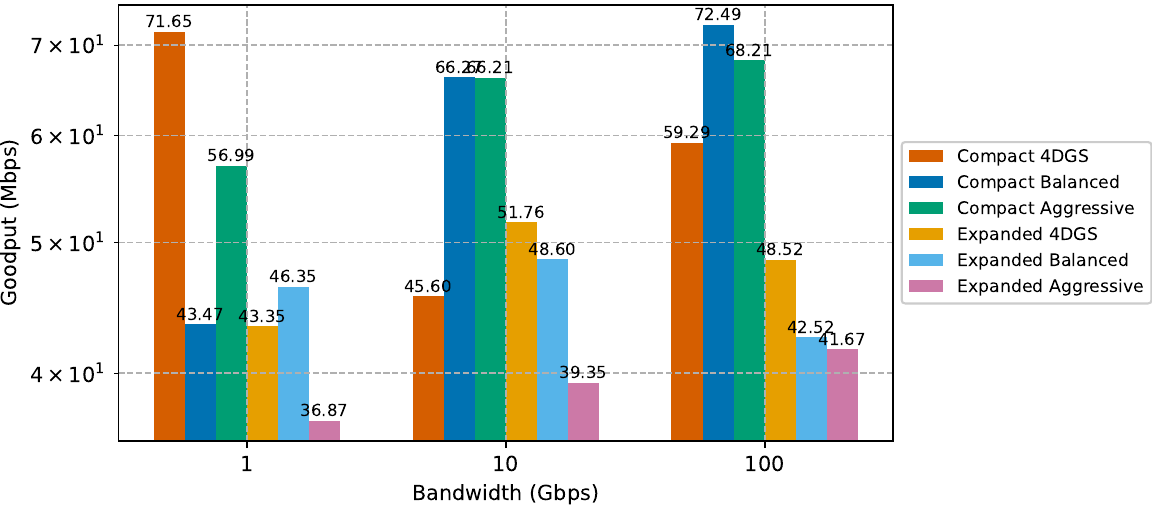}%
    }
    \caption{Network transfer rates as a function of the available bandwidth.}
    \label{fig:free5gc_bandwidth_rate_results}
\end{figure}

Fig.~\ref{fig:free5gc_bandwidth_rate_results} complements the delay-oriented analysis by reporting the throughput and goodput obtained under the evaluated bandwidth profiles. Throughput characterizes the observed transfer rate over the user-plane path, whereas goodput captures the effective application-level rate at which useful immersive-scene payload is received by the client. The results indicate that expanded-format delivery can achieve higher observed throughput because the larger amount of transferred data keeps the transport path active for longer periods. However, this behavior does not imply better immersive streaming performance, since the expanded formats also produce the longest download times and higher startup delays.

Goodput provides a more direct measure of useful content-delivery efficiency. Compact representations maintain favorable goodput despite their smaller transferred size, indicating that compressed model-level delivery can transmit the useful scene payload efficiently without requiring prolonged transfer sessions. In contrast, expanded sequences require substantially larger data volumes and a greater number of transfer objects to deliver the same immersive content. Therefore, high goodput by itself is not sufficient to characterize efficient immersive delivery; the transmitted payload size, content organization, and time required to make the scene available at the receiver must also be considered.

The scalability analysis examines the interaction among compression level, delivery format, and concurrent access. The experiments consider 1, 3, and 6 simultaneous clients, making it possible to assess how the evaluated strategies behave when multiple users share the same server, transport, and user-plane forwarding resources.

\begin{figure}[t]
    \centering
    \subfloat[Download time.\label{fig:free5gc_download_vs_users}]{%
        \includegraphics[width=\linewidth]{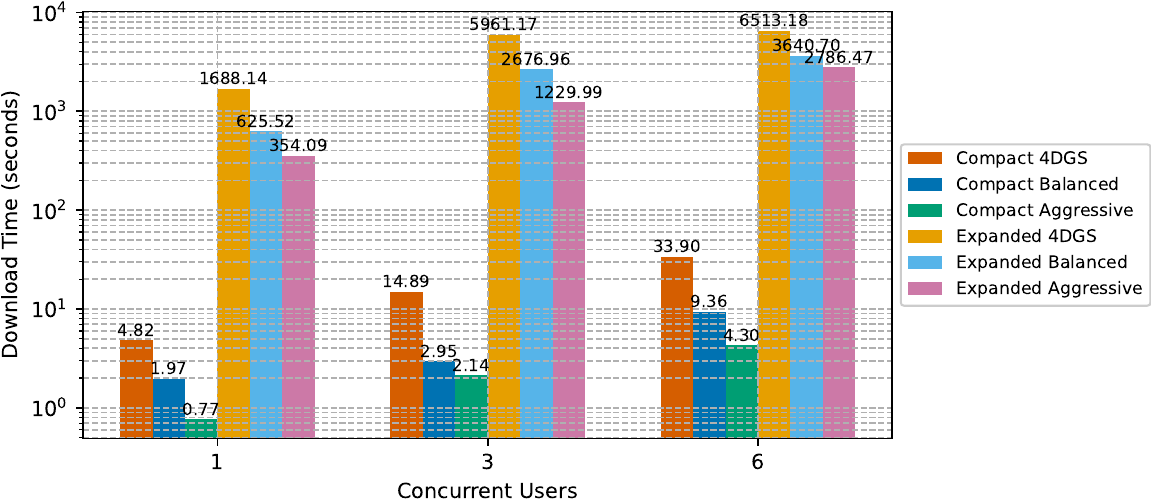}%
    }\par\vspace{0.5em}
    \subfloat[Startup delay.\label{fig:free5gc_startup_vs_users}]{%
        \includegraphics[width=\linewidth]{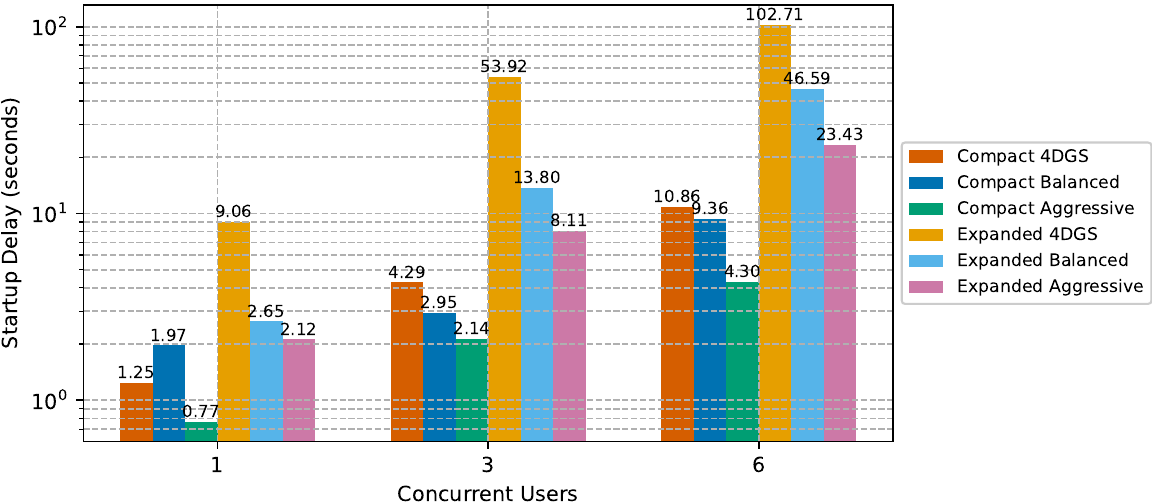}%
    }
    \caption{Network delay metrics as a function of the number of concurrent users.}
    \label{fig:free5gc_users_delay_results}
\end{figure}

Fig.~\ref{fig:free5gc_users_delay_results} presents the download time and startup delay obtained for the evaluated delivery strategies as the number of concurrent clients increases. Compact model-level delivery provides the most favorable scalability behavior because each client receives only a small number of compact files. Native 4DGS representations and compressed scene models maintain relatively low download times and startup delays even under higher concurrency levels. Among the compressed alternatives, the \textit{Aggressive} configuration consistently achieves the lowest delay values due to its smaller representation size, followed by the \textit{Balanced} configuration.

In contrast, delivery based on expanded formats is more sensitive to concurrent access because both the original and compression-derived 300-PLY sequences require hundreds of file transfers per client. Although compression reduces the size of these sequences, their delay values remain considerably higher than those obtained with compact formats. This behavior indicates that scalability is determined not only by representation size, but also by content organization, object-level transfer overhead, and the number of independent files requested by each client.

Although increasing the number of concurrent clients generally leads to higher download times and startup delays, this relationship is not strictly linear. The observed behavior reflects the combined effects of TCP congestion control, HTTP connection scheduling, operating-system buffering, and user-plane packet forwarding within the experimental platform. Under these conditions, the available network and server resources are dynamically shared among active flows, producing variations that depend on both the delivery format and the current level of concurrency.

\begin{figure}[t]
    \centering
    \subfloat[Throughput.\label{fig:free5gc_throughput_vs_users}]{%
        \includegraphics[width=\linewidth]{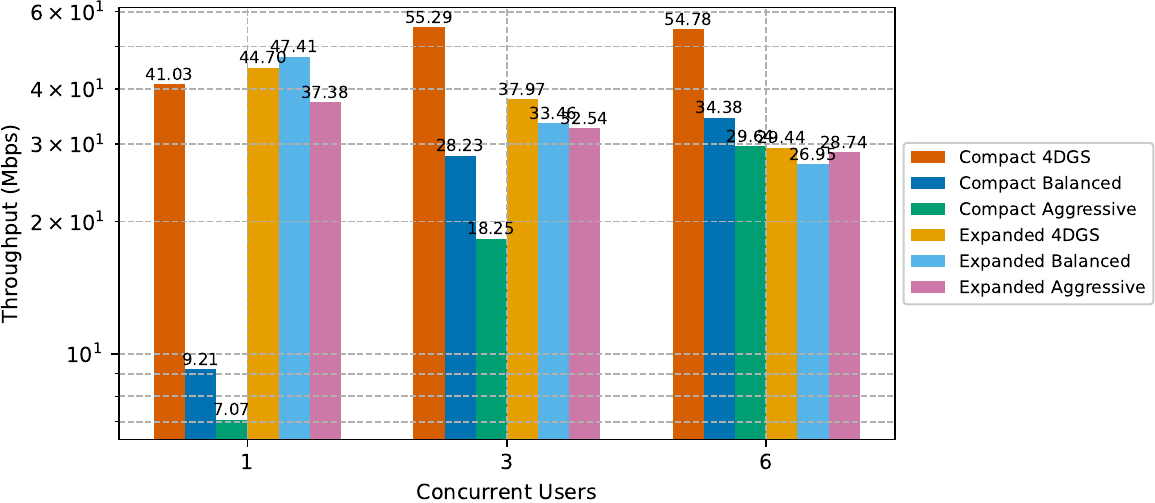}%
    }\par\vspace{0.5em}
    \subfloat[Goodput.\label{fig:free5gc_goodput_vs_users}]{%
        \includegraphics[width=\linewidth]{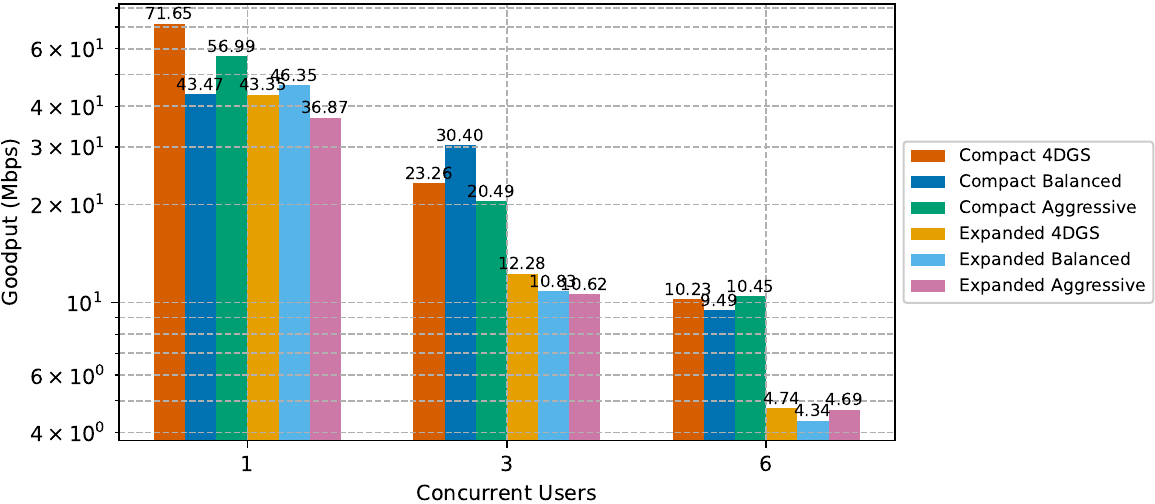}%
    }
    \caption{Network transfer rates as a function of the number of concurrent users.}
    \label{fig:free5gc_users_rate_results}
\end{figure}

Fig.~\ref{fig:free5gc_users_rate_results} analyzes throughput and goodput as the number of concurrent users increases. The throughput results show that compact and expanded delivery strategies respond differently to shared access conditions. Compact model-level delivery maintains efficient transfer behavior under concurrency because multiple simultaneous compact transfers keep the path active without introducing the object-management overhead associated with expanded sequences. In contrast, expanded-format delivery exhibits lower efficiency as concurrency increases, indicating higher contention and less efficient transfer scheduling when multiple clients request many reconstructed files simultaneously.

The goodput results provide stronger evidence of congestion-related effects at the application layer. As the number of concurrent clients increases, the efficiency of useful payload delivery decreases, with a more pronounced degradation for expanded sequence delivery. This result indicates that less useful immersive-scene data is delivered per unit of time when several clients simultaneously request hundreds of PLY files. In contrast, compact compressed representations preserve higher useful-delivery efficiency because each client receives a smaller payload organized into fewer transfer objects.

Overall, the extended network evaluation shows that expanded immersive scene delivery is limited not only by data size, but also by content organization and transfer-object overhead. Compact 4DGS-based delivery, especially when combined with compression, reduces download time, startup delay, and goodput degradation under concurrency. In contrast, expanded PLY-based delivery remains less scalable because hundreds of files must be transmitted and coordinated for playback.

\subsection{Computational Resource Consumption}

In addition to network-level metrics, the free5GC-based evaluation also considered the computational cost introduced by the different Gaussian-based immersive scene delivery strategies. For this purpose, CPU usage was measured on both virtual machines shown in Fig.~\ref{fig:free5gc_implementation}, where the free5GC-based user-plane path and client-side delivery processes may introduce additional processing overhead. This analysis complements the network-transmission results by determining whether the evaluated delivery strategies affect only network performance or also impose relevant computational load during content delivery.

\begin{figure}[h!]
    \centering
    \includegraphics[width=\linewidth]{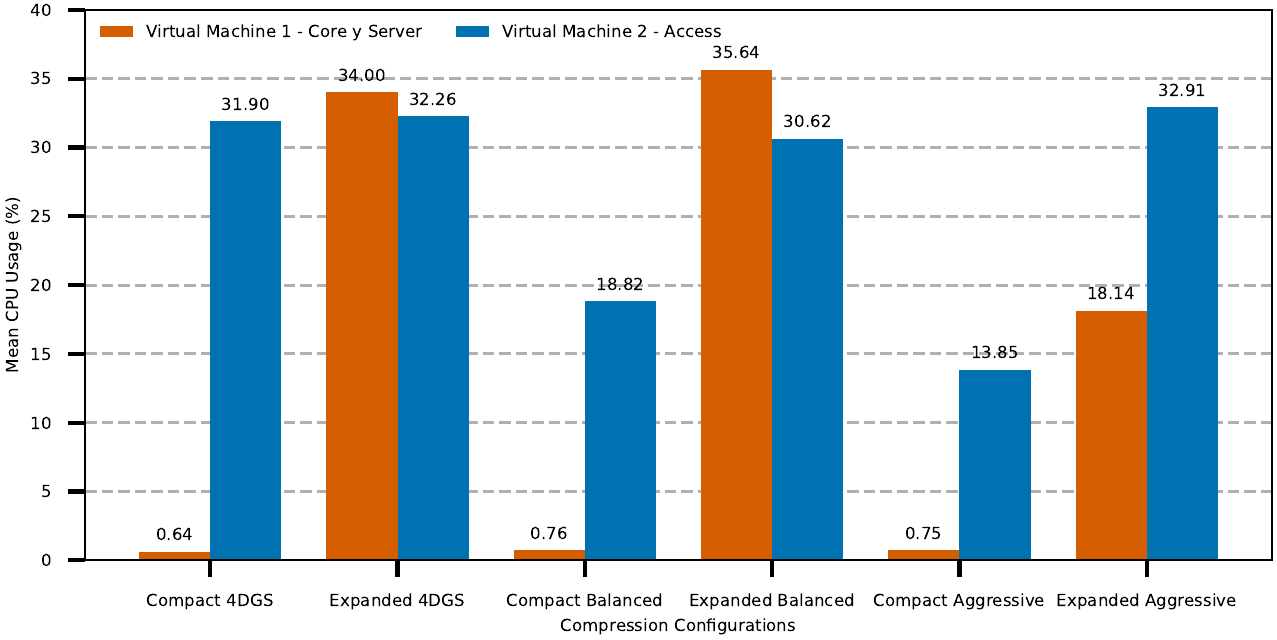}
    \caption{Mean CPU usage comparison between VM1 (core and server) and VM2 (access).}
\label{fig:free5gc_cpu_host_vm2}
\end{figure}

\begin{figure}[h!]
    \centering
    \includegraphics[width=\linewidth]{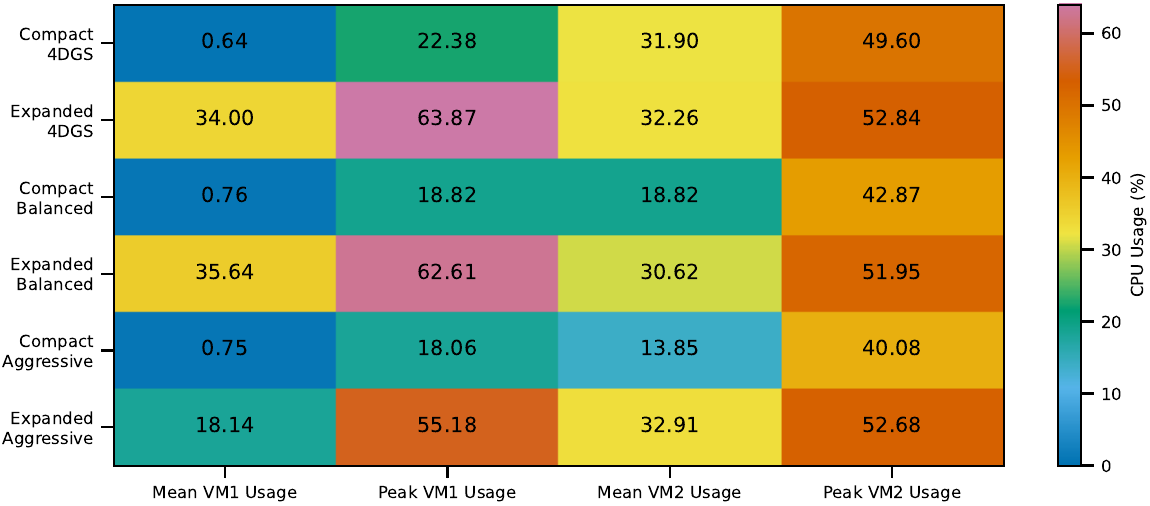}
\caption{CPU usage heatmap for the free5GC-based delivery experiments.}
\label{fig:free5gc_cpu_heatmap}
\end{figure}

Figs.~\ref{fig:free5gc_cpu_host_vm2} and~\ref{fig:free5gc_cpu_heatmap} summarize the CPU usage observed during the free5GC-based delivery experiments. Fig.~\ref{fig:free5gc_cpu_host_vm2} compares the mean CPU usage of VM1 and VM2, whereas Fig.~\ref{fig:free5gc_cpu_heatmap} provides a more detailed breakdown into total, user-level, and system-level CPU components. Together, these figures help identify where the main processing load is concentrated and whether the observed computational cost is primarily associated with application-level execution or lower-level system operations.

The results show that CPU usage is generally higher on VM2 (Access) for most of the evaluated configurations. This indicates that a relevant portion of the processing cost is concentrated on the access-side user plane, where packet handling, tunnel processing, file reception, and client-side delivery operations are performed. The heatmap further shows that system-level CPU usage is more significant than user-level CPU usage in several cases, suggesting that the main overhead is not dominated by the application logic itself, but rather by networking, file I/O, and the management of multiple transfer operations. This behavior is consistent with the free5GC-based environment, where the user-plane path introduces additional processing steps compared with a direct transmission setup.

In particular, sequence-based delivery increases processing demand because it requires multiple file-handling tasks and repeated transfer operations. In contrast, compact model-level delivery reduces file operations and limits part of the computational overhead. Thus, these results complement the network-level analysis by showing that the delivery format affects not only download time and goodput, but also the computational resources required by the free5GC delivery path.

\subsection{Practical Implications for 5G/B5G Deployment}

The proposed evaluation was conducted over a standards-compliant 5G core network implemented with free5GC and a simulated RAN/UE environment (free-ran-ue). This experimental platform provides a reproducible end-to-end user-plane infrastructure for analyzing application-layer immersive scene delivery, including HTTP-based content transfer, bandwidth provisioning, and concurrent access. Consequently, the presented results characterize the interaction between Gaussian-based scene representations, compression strategies, and the 5G user-plane architecture rather than the detailed behavior of the radio interface.

In practical deployments, additional radio-layer mechanisms such as adaptive modulation and coding, HARQ retransmissions, packet losses, carrier aggregation, and user mobility may introduce throughput fluctuations, latency variations, jitter, or packet reordering. These aspects were intentionally outside the scope of this work because the objective was to isolate the impact of scene representation, compression, and delivery strategy under controlled network conditions. Nevertheless, these mechanisms primarily affect the transport conditions experienced by the application rather than the relative amount of transmitted data. Since compact model-level delivery significantly reduces both payload size and the number of transfer operations, it is expected to remain more resilient to adverse radio conditions than expanded scene delivery, which requires transmitting hundreds of independent files.

\section{Conclusions and Future Work}

This paper evaluated compression techniques for 3DGS-based immersive scene streaming over a 5G/B5G experimental platform, considering their impact on reconstruction fidelity, rendering quality, transmission efficiency, and scalability. The results show that compression reduces representation size and transmission overhead while preserving acceptable visual quality when appropriate configurations are selected: balanced settings offer a practical trade-off between size reduction and fidelity, whereas aggressive settings favor maximum compression at the cost of quality degradation. The evaluation also shows that delivery strategy strongly affects end-to-end performance, since compact model-level delivery and compressed scene representations improve download time and scalability, while expanded PLY-based sequences introduce higher transfer delays and reduced scalability even under high-bandwidth conditions. These findings confirm the need to jointly design compression and delivery mechanisms for efficient immersive scene streaming over 5G/B5G networks.

Future work will extend the proposed framework toward radio-aware evaluation by incorporating realistic channel conditions, adaptive modulation and coding, mobility patterns, and packet-loss models. In addition, adaptive compression and delivery mechanisms will be investigated to dynamically adjust Gaussian-based scene representations according to network conditions and application requirements.

\section*{Acknowledgments}
The authors thank Universidad del Cauca, the Electronics and Telecommunications
Engineering Program, and the Department of Telematics for supporting the
development of this research work. 



%

\bibliographystyle{IEEEtran}
\bibliography{refs}

@article{Toward6G,
  author={Shen, Xuemin and Gao, Jie and Li, Mushu and Zhou, Conghao and Hu, Shisheng and He, Mingcheng and Zhuang, Weihua},
  title={Toward Immersive Communications in 6G},
  journal={Frontiers in Computer Science},
  volume={4},
  pages={1068478},
  year={2023},
  doi={10.3389/fcomp.2022.1068478},
  publisher={Frontiers Media SA},
  note={doi: 10.3389/fcomp.2022.1068478}
}

@article{akyildiz2022holographic,
  title={Holographic-type communication: A new challenge for the next decade},
  author={Akyildiz, Ian F and Guo, Hongzhi},
  journal={ITU Journal on Future and Evolving Technologies},
  volume={3},
  number={2},
  pages={421--442},
  year={2022},
  doi={10.52953/YRLL3571},
  note={doi: 10.52953/YRLL3571}
}

@article{petkova2024way,
  title={On the Way to Holographic-Type Communications: Perspectives and Enabling Technologies},
  author={Petkova, Radostina and Bozhilov, Ivaylo and Manolova, Agata and Tonchev, Krasimir and Poulkov, Vladimir},
  journal={IEEE Access},
  year={2024},
  publisher={IEEE}
}

@article{MixedTelepresence,
doi = {10.1088/1757-899X/864/1/012081},
year = {2020},
month = {may},
publisher = {IOP Publishing},
volume = {864},
number = {1},
pages = {012081},
author = {Fazliaty Edora Fadzli and Ajune Wanis Ismail and Mohamad Yahya Fekri Aladin and Nur Zuraifah Syazrah Othman},
title = {A Review of Mixed Reality Telepresence},
journal = {IOP Conference Series: Materials Science and Engineering},
  note={doi: 10.1088/1757-899X/864/1/012081}
}

@inproceedings{comparative2024,
author = {Li, Na and Zhu, Mufeng and Wang, Shuoqian and Liu, Yao},
title = {A Comparative Study of K-Planes vs. V-PCC for 6-DoF Volumetric Video Representation},
year = {2024},
isbn = {9798400706189},
publisher = {Association for Computing Machinery},
address = {New York, NY, USA},
doi = {10.1145/3652212.3652227},
booktitle = {Proceedings of the 16th International Workshop on Immersive Mixed and Virtual Environment Systems},
pages = {92–98},
numpages = {7},
location = {Bari, Italy},
series = {MMVE '24},
  note={doi: 10.1145/3652212.3652227}
}

@article{realtime2023,
author = {Eck, Ulrich and Wechner, Michael and Pankratz, Frieder and Yu, Kevin and Lazarovici, Marc and Navab, Nassir},
year = {2023},
month = {09},
pages = {10199},
title = {Real-Time 3D Reconstruction Pipeline for Room-Scale, Immersive, Medical Teleconsultation},
volume = {13},
journal = {Applied Sciences},
doi = {10.3390/app131810199},
  note={doi: 10.3390/app131810199}
}

@INPROCEEDINGS{TowardVRAND3DUser_Avatar2,
  author={Song, Hail},
  booktitle={2024 IEEE Conference on Virtual Reality and 3D User Interfaces Abstracts and Workshops (VRW)}, 
  title={Toward Realistic 3D Avatar Generation with Dynamic 3D Gaussian Splatting for AR/VR Communication}, 
  year={2024},
  volume={},
  number={},
  pages={869-870},
  doi={10.1109/VRW62533.2024.00356},
  note={doi: 10.1109/VRW62533.2024.00356}
}

@Article{Avatar10,
AUTHOR = {Petkova, Radostina and Bozhilov, Ivaylo and Nikolova, Desislava and Vladimirov, Ivaylo and Manolova, Agata},
TITLE = {Taxonomy and Survey of Current 3D Photorealistic Human Body Modelling and Reconstruction Techniques for Holographic-Type Communication},
JOURNAL = {Electronics},
VOLUME = {12},
YEAR = {2023},
NUMBER = {22},
ARTICLE-NUMBER = {4705},
ISSN = {2079-9292},
DOI = {10.3390/electronics12224705},
  note={doi: 10.3390/electronics12224705}
}

@article{Jiang2024GaussianPortraits,
	title = {Fast {3D} {Stylized} {Gaussian} {Portrait} {Generation} {From} a {Single} {Image} {With} {Style} {Aligned} {Sampling} {Loss}},
	volume = {12},
	copyright = {https://creativecommons.org/licenses/by-nc-nd/4.0/},
	issn = {2169-3536},
	doi = {10.1109/ACCESS.2024.3392568},
	language = {en},
	urldate = {2024-11-17},
	journal = {IEEE Access},
	author = {Jiang, Shangming and Yu, Xinyou and Guo, Weijun and Huang, Junling},
	year = {2024},
	pages = {58651--58660},
  note={doi: 10.1109/ACCESS.2024.3392568}
}

@article{Saliency-Guided,
author = {Ruiu, Pietro and Mascia, Lorenzo and Grosso, Enrico},
year = {2024},
month = {05},
pages = {36},
title = {Saliency-Guided Point Cloud Compression for 3D Live Reconstruction},
volume = {8},
journal = {Multimodal Technologies and Interaction},
doi = {10.3390/mti8050036},
  note={doi: 10.3390/mti8050036}
}

@inproceedings{TowardFullScene,
author = {Shi, Jianxin and Zhang, Miao and Shen, Linfeng and Liu, Jiangchuan and Zhang, Yuan and Pu, Lingjun and Xu, Jingdong},
title = {Towards Full-scene Volumetric Video Streaming via Spatially Layered Representation and NeRF Generation},
year = {2024},
isbn = {9798400706134},
publisher = {Association for Computing Machinery},
address = {New York, NY, USA},
doi = {10.1145/3651863.3651879},
booktitle = {Proceedings of the 34th Workshop on Network and Operating System Support for Digital Audio and Video},
pages = {22–28},
numpages = {7},
location = {Bari, Italy},
series = {NOSSDAV '24},
  note={doi: 10.1145/3651863.3651879}
}

@article{bagdasarian20253dgszipsurvey3dgaussian,
    author = {Bagdasarian, M. T. and Knoll, P. and Li, Y. and Barthel, F. and Hilsmann, A. and Eisert, P. and Morgenstern, W.},
    title = {3DGS.zip: A Survey on 3D Gaussian Splatting Compression Methods},
    journal = {Computer Graphics Forum},
    pages = {e70078},
    year = {2025},
    doi = {10.1111/cgf.70078},
  note={doi: 10.1111/cgf.70078}
}

@article{Compression3DGS_survey,
  title={Compression in 3D Gaussian Splatting: A Survey of Methods, Trends, and Future Directions},
  author={Muhammad Salman Ali and Chaoning Zhang and Marco Cagnazzo and Giuseppe Valenzise and Enzo Tartaglione and Sung-Ho Bae},
  journal={IEEE Transactions on Circuits and Systems for Video Technology},
  pages={1--1},
  year={2026},
  doi={10.1109/TCSVT.2026.3676048},
  note={doi: 10.1109/TCSVT.2026.3676048},
}

@misc{1_lee2025optimizedminimal4dgaussian,
      title={Optimized Minimal 4D Gaussian Splatting}, 
      author={Minseo Lee and Byeonghyeon Lee and Lucas Yunkyu Lee and Eunsoo Lee and Sangmin Kim and Seunghyeon Song and Joo Chan Lee and Jong Hwan Ko and Jaesik Park and Eunbyung Park},
      year={2025},
      eprint={2510.03857},
      archivePrefix={arXiv},
      primaryClass={cs.CV},
}

@misc{2_azzarelli2024waveplanescompact_hexplanes,
      title={WavePlanes: Compact Hex Planes for Dynamic Novel View Synthesis}, 
      author={Adrian Azzarelli and Nantheera Anantrasirichai and David R Bull},
      year={2024},
      eprint={2312.02218},
      archivePrefix={arXiv},
      primaryClass={cs.CV},
}

@article{3_Reducing_memory_sh_reduction,
   title={Reducing the Memory Footprint of 3D Gaussian Splatting},
   volume={7},
   ISSN={2577-6193},
   DOI={10.1145/3651282},
   number={1},
   journal={Proceedings of the ACM on Computer Graphics and Interactive Techniques},
   publisher={Association for Computing Machinery (ACM)},
   author={Papantonakis, Panagiotis and Kopanas, Georgios and Kerbl, Bernhard and Lanvin, Alexandre and Drettakis, George},
   year={2024},
   month=may, pages={1–17},
  note={doi: 10.1145/3651282}
}

@misc{4_huang2025entropygsefficient_entropycoding,
      title={EntropyGS: An Efficient Entropy Coding on 3D Gaussian Splatting}, 
      author={Yuning Huang and Jiahao Pang and Fengqing Zhu and Dong Tian},
      year={2025},
      eprint={2508.10227},
      archivePrefix={arXiv},
      primaryClass={cs.CV},
}

@misc{5_fan2024lightgaussianunbounded3dgaussian,
      title={LightGaussian: Unbounded 3D Gaussian Compression with 15x Reduction and 200+ FPS}, 
      author={Zhiwen Fan and Kevin Wang and Kairun Wen and Zehao Zhu and Dejia Xu and Zhangyang Wang},
      year={2024},
      eprint={2311.17245},
      archivePrefix={arXiv},
      primaryClass={cs.CV},
}

@InProceedings{4DGS,
      author    = {Wu, Guanjun and Yi, Taoran and Fang, Jiemin and Xie, Lingxi and Zhang, Xiaopeng and Wei, Wei and Liu, Wenyu and Tian, Qi and Wang, Xinggang},
      title     = {4D Gaussian Splatting for Real-Time Dynamic Scene Rendering},
      booktitle = {Proceedings of the IEEE/CVF Conference on Computer Vision and Pattern Recognition (CVPR)},
      month     = {June},
      year      = {2024},
      pages     = {20310-20320},
      doi       = {10.1109/CVPR52733.2024.01920},
      note      = {doi: 10.1109/CVPR52733.2024.01920}
}

@Article{3DGS,
      author       = {Kerbl, Bernhard and Kopanas, Georgios and Leimk{\"u}hler, Thomas and Drettakis, George},
      title        = {3D Gaussian Splatting for Real-Time Radiance Field Rendering},
      journal      = {ACM Transactions on Graphics},
      number       = {4},
      volume       = {42},
      month        = {July},
      year         = {2023},
      doi          = {10.1145/3592433},
  note={doi: 10.1145/3592433}
}

@INPROCEEDINGS{colmap,
  author={Schönberger, Johannes L. and Frahm, Jan-Michael},
  booktitle={2016 IEEE Conference on Computer Vision and Pattern Recognition (CVPR)}, 
  title={Structure-from-Motion Revisited}, 
  year={2016},
  volume={},
  number={},
  pages={4104-4113},
  doi={10.1109/CVPR.2016.445},
  note={doi: 10.1109/CVPR.2016.445}
}

@inproceedings{PSNR,
  author    = {Hor{\'e}, Alain and Ziou, Djemel},
  title     = {Image Quality Metrics: PSNR vs. SSIM},
  booktitle = {2010 20th International Conference on Pattern Recognition},
  pages     = {2366--2369},
  year      = {2010},
  doi       = {10.1109/ICPR.2010.579},
  note={doi: 10.1109/ICPR.2010.579}
}

@InProceedings{LPIPS,
author = {Zhang, Richard and Isola, Phillip and Efros, Alexei A. and Shechtman, Eli and Wang, Oliver},
title = {The Unreasonable Effectiveness of Deep Features as a Perceptual Metric},
booktitle = {Proceedings of the IEEE Conference on Computer Vision and Pattern Recognition (CVPR)},
month = {June},
year = {2018}
}

@article{SSIM,
  author    = {Zhou Wang and Alan C. Bovik and Hamid R. Sheikh and Eero P. Simoncelli},
  title     = {Image Quality Assessment: From Error Visibility to Structural Similarity},
  journal   = {IEEE Transactions on Image Processing},
  volume    = {13},
  number    = {4},
  pages     = {600--612},
  year      = {2004},
  publisher = {IEEE},
  doi       = {10.1109/TIP.2003.819861},
  note={doi: 10.1109/TIP.2003.819861}
}

@ARTICLE{VMAF,
  author={Bampis, Christos G. and Li, Zhi and Bovik, Alan C.},
  journal={IEEE Transactions on Circuits and Systems for Video Technology}, 
  title={Spatiotemporal Feature Integration and Model Fusion for Full Reference Video Quality Assessment}, 
  year={2019},
  volume={29},
  number={8},
  pages={2256-2270},
  doi={10.1109/TCSVT.2018.2868262},
  note={doi: 10.1109/TCSVT.2018.2868262}
}

@article{free5gc,
  author={Mukute, Tariro and Mamushiane, Lusani and Lysko, Albert A. and Modroiu, Elena-Ramona and Magedanz, Thomas and Mwangama, Joyce B.},
  title={Control Plane Performance Benchmarking and Feature Analysis of Popular Open-Source 5G Core Networks: OpenAirInterface, Open5GS, and free5GC},
  journal={IEEE Access},
  volume={12},
  pages={113336--113360},
  year={2024},
  doi={10.1109/ACCESS.2024.3441725},
  note={doi: 10.1109/ACCESS.2024.3441725}
}

@INPROCEEDINGS{dynerf_dataset,
  author={Li, Tianye and Slavcheva, Mira and Zollhoefer, Michael and Green, Simon and Lassner, Christoph and Kim, Changil and Schmidt, Tanner and Lovegrove, Steven and Goesele, Michael and Newcombe, Richard and Lv, Zhaoyang},
  booktitle={2022 IEEE/CVF Conference on Computer Vision and Pattern Recognition (CVPR)}, 
  title={Neural 3D Video Synthesis from Multi-view Video}, 
  year={2022},
  volume={},
  number={},
  pages={5511-5521},
  doi={10.1109/CVPR52688.2022.00544},
  note={doi: 10.1109/CVPR52688.2022.00544}
  }

@techreport{itu_p910,
  author      = {{ITU-T}},
  title       = {{Recommendation ITU-T P.910: Subjective video quality assessment methods for multimedia applications}},
  institution = {International Telecommunication Union},
  type        = {Recommendation},
  number      = {P.910},
  year        = {2023}
}

@techreport{itu_bt500,
  author      = {{ITU-R}},
  title       = {{Recommendation ITU-R BT.500: Methodologies for the subjective assessment of the quality of television images}},
  institution = {International Telecommunication Union},
  type        = {Recommendation},
  number      = {BT.500},
  year        = {2023}
}

@inproceedings{subramanyam2020digitalhumans,
  author    = {Subramanyam, Shishir and Li, Jie and Viola, Ivan and Cesar, Pablo},
  title     = {Comparing the Quality of Highly Realistic Digital Humans in 3DoF and 6DoF: A Volumetric Video Case Study},
  booktitle = {2020 IEEE Conference on Virtual Reality and 3D User Interfaces (VR)},
  pages     = {127--136},
  year      = {2020},
  doi       = {10.1109/VR46266.2020.00031}
}

\section{Biography}

\begin{IEEEbiography}[{\includegraphics[width=1in,height=1.25in,clip,keepaspectratio]{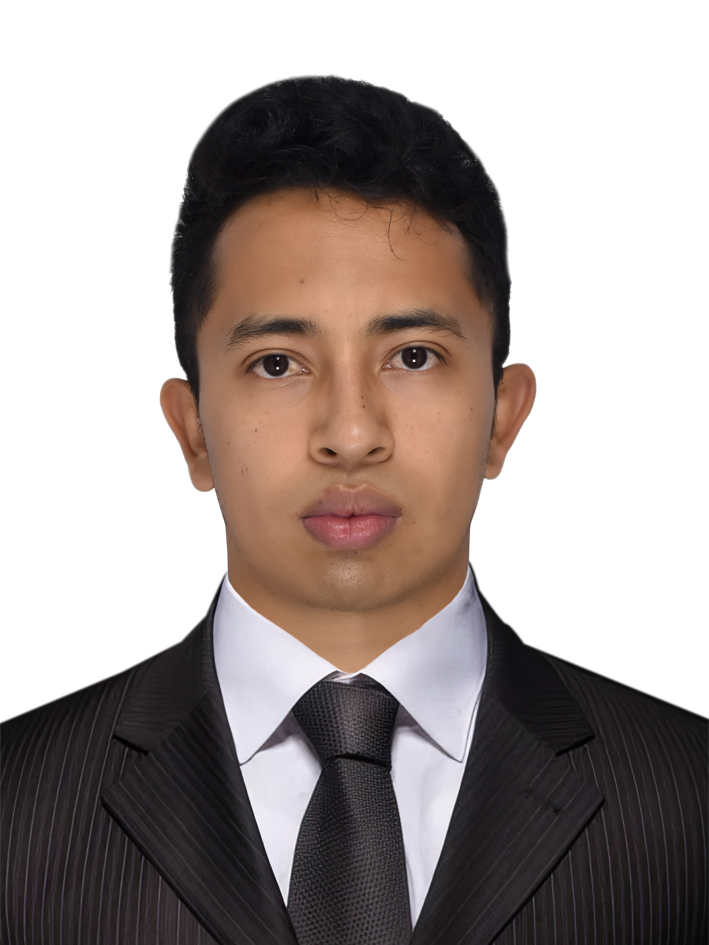}}]{Jhojan Asdrubal Orozco Mompotes}
is an Electronics and Telecommunications Engineer from the University of Cauca, Colombia. His research interests include mobile and next-generation networks, communication systems, immersive media delivery, 3D/4D Gaussian Splatting, 3D scene compression, computer vision, and artificial intelligence applied to immersive communication systems.
\end{IEEEbiography}

\begin{IEEEbiography}[{\includegraphics[width=1in,height=1.25in,clip,keepaspectratio]{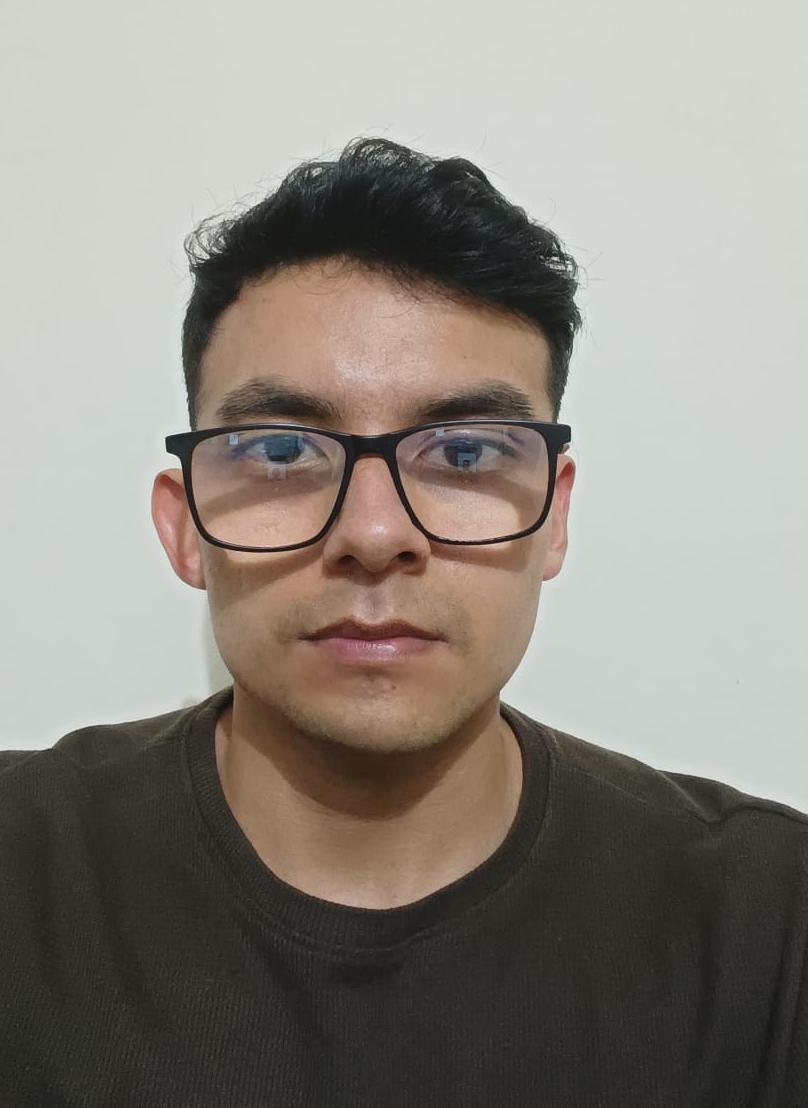}}]{Andres Felipe Muñoz Prado} is an Electronics and Telecommunications Engineer from the University
of Cauca, Colombia. His research interests include mobile and next-generation
networks, 5G/B5G communication systems, immersive media delivery, 3D scene
compression, Gaussian-based scene representations, and artificial intelligence
applied to communication networks.
\end{IEEEbiography}

\begin{IEEEbiography}[{\includegraphics[width=1in,height=1.25in,clip,keepaspectratio]{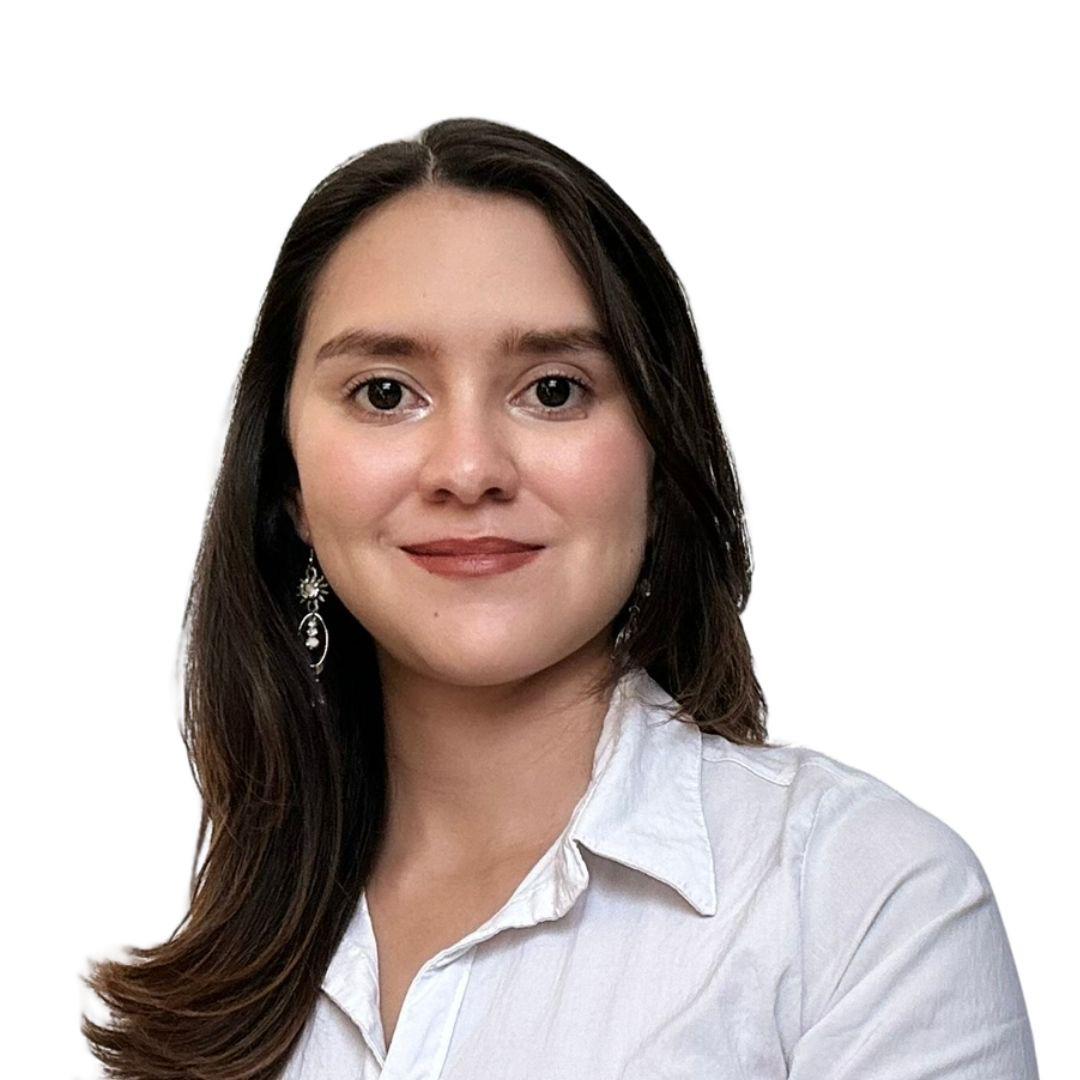}}]{Daniela Andrea Diaz Medina}
is an Electronics and Telecommunications Engineer from the University
of Cauca, Colombia.Her research interests include mobile and next-generation
networks, 5G/B5G communication systems, immersive media delivery, 3D scene
compression, Gaussian-based scene representations, and artificial intelligence
applied to communication networks
\end{IEEEbiography}

\begin{IEEEbiography}[{\includegraphics[width=1in,height=1.25in,clip,keepaspectratio]{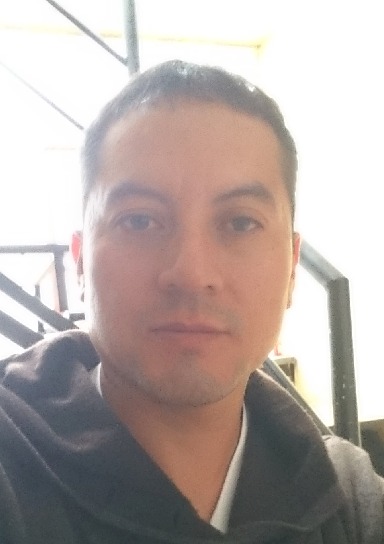}}]{Carlos Hernan Tobar Arteaga}
received the Bachelor degree in electronics and telecommunications engineering, the M.Sc. degree in electronics and telecommunications, and the Ph.D. degree in telematics engineering from the University of Cauca, Popay\'{a}n, Colombia, in 2004, 2012, and 2021, respectively. He is a professor and researcher at Universidad del Cauca, Colombia. His research interests include immersive and interactive systems.
\end{IEEEbiography}


\vfill

\end{document}